\documentclass[10pt,twocolumn,letterpaper]{article}

\usepackage{cuted}
\usepackage[pagenumbers]{cvpr}

\makeatletter
\renewcommand\paragraph{\@startsection{paragraph}{4}{\z@}%
  {1.0ex \@plus 0.25ex \@minus 0.15ex}%
  {-1em}%
  {\normalfont\normalsize\bfseries}}
\makeatother
\definecolor{cvprblue}{rgb}{0.21,0.49,0.74}
\usepackage[pagebackref,breaklinks,colorlinks,allcolors=cvprblue]{hyperref}
\usepackage[table]{xcolor}
\usepackage{microtype}
\def\confName{CVPR}
\def\confYear{2027}

\title{OneExo: From One Demonstration to Generalizable Humanoid Loco-Manipulation with Exocentric Imagination}

\author{
\textbf{Xuhang Chen}$^{1,*}$ \quad
\textbf{Yinghao Li}$^{1,2,*}$ \quad
\textbf{Zhizhao Liang}$^{1}$ \quad
\textbf{Yuanxiao Liu}$^{1}$ \quad
\textbf{Tianyu Li}$^{3}$ \\
\textbf{Dan Niu}$^{4}$ \quad
\textbf{Yi-Lin Wei}$^{1,\dagger}$ \quad
\textbf{Wei-Shi Zheng}$^{1,2,\dagger}$ \\[4pt]
$^{1}$Sun Yat-sen University \quad
 $^{2}$Shenzhen Loop Area Institute \quad
$^{3}$Fudan University \quad $^{4}$Southeast University \\[4pt]
{\small $^{*}$Equal contribution \quad $^{\dagger}$Corresponding author}
}

\usepackage{booktabs,tabularx}

\begin{document}
\maketitle

\begin{strip}
    \centering
    \includegraphics[width=\textwidth]{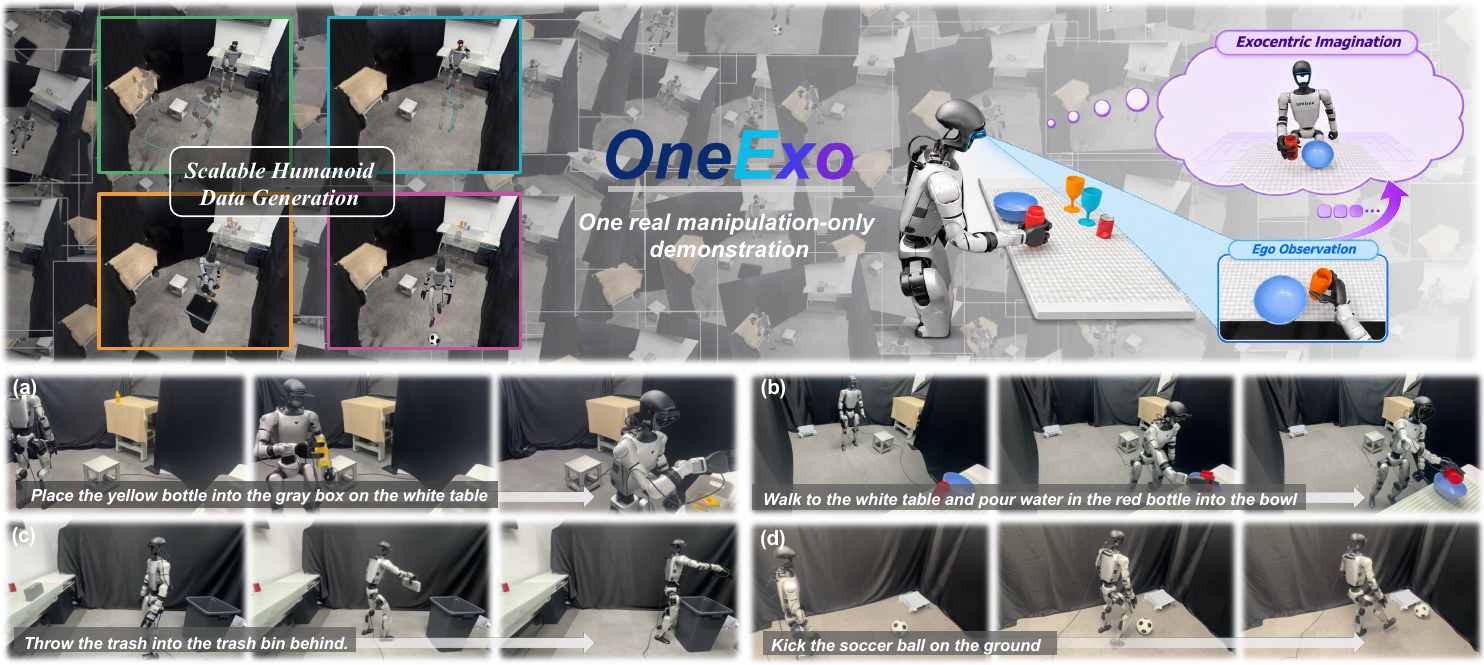}
    \captionof{figure}{
        Given a single real-world manipulation demonstration, \textbf{OneExo} synthesizes diverse full-body trajectories in a digital twin (\textbf{top-left}) and learns to imagine body-anchored exocentric representations purely from onboard observations and proprioception (\textbf{top-right}). Trained exclusively in simulation, the resulting policy achieves robust zero-shot real-world deployment across four long-horizon loco-manipulation tasks: \textbf{(a)} Pick and place, \textbf{(b)} Water pouring, \textbf{(c)} Trash throwing, and \textbf{(d)} Ball kicking (\textbf{bottom}).
    }
    \label{fig:teaser}
\end{strip}

\begin{abstract}
Achieving generalizable humanoid loco-manipulation across diverse workspaces remains constrained by the scarcity of high-quality robot interaction data and limited onboard observations. Existing methods, often relying on costly real-world data collection and predominantly egocentric observations, struggle to acquire data efficiently and fail to handle body-aware spatial reasoning. This paper proposes \textbf{OneExo}, a real-to-sim-to-real framework that enables scalable humanoid whole-body trajectory synthesis and body-anchored exocentric representation learning through a shared digital twin, using only a single real-world manipulation-only demonstration per task. By integrating 3D Gaussian Splatting with physics simulation, OneExo allows \textbf{Coarse-Fine Loco-Manipulation Synthesis} to efficiently generate global locomotion trajectories while densely augmenting object-centric interactions, with closed-loop whole-body tracking and visual constraints preserving execution fidelity and task observability.
To enhance egocentric perception with whole-body spatial context, we introduce \textbf{Body-Anchored Cross-View Alignment} that embeds rendered whole-body poses as visual queries to aggregate body-relevant scene features.  Guided by privileged exocentric supervision from the digital twin, the model learns to imagine exocentric robot-scene representations while relying solely on onboard observations and proprioception at deployment.
Across four tasks, OneExo synthesizes over 3,200 demonstrations. Fine-tuned solely on this synthetic dataset, GR00T-N1.7 transfers zero-shot to physical Unitree G1 humanoids, outperforming policies trained on limited real-world data by 17.5\%. Moreover, integrating BACA into VLA policies consistently boosts average task success across both simulation and real-world evaluations.
\normalfont\textbf{Project page:} \href{https://zhuikicn.github.io/OneExo-project-page/}{https://zhuikicn.github.io/OneExo-project-page/}

\end{abstract}

\section{Introduction}
\label{sec:intro}

Humanoid robotics has witnessed significant advances in dynamic locomotion and whole-body control, establishing a solid foundation for diverse loco-manipulation tasks~\cite{liao2026supermimic, sonic, homie, ze2025twist, ze2025twist2, he2025asap, li2026omniinteractunifiedwholebodyinteraction}. However, the high cost of collecting diverse interaction data on physical humanoids remains a major obstacle to learning generalizable visuomotor policies~\cite{lin2026humanoidmimicgen, nai2026humi, wang2026vlk}.  Consequently, leveraging simulation to synthesize scalable training data from minimal real-world demonstrations has attracted increasing attention.

Recently, demonstration-driven data generation~\cite{mandlekar2023mimicgen, xue2025demogen, jiang2024dexmimicen} and 3D Gaussian Splatting-based real-to-sim-to-real pipelines~\cite{qureshi2024splatsim, wu2025rlgsbridge, han2026re3sim, jiang2026gsworld} have shown compelling progress in tabletop manipulation. However, unlike stationary tabletop setups, humanoids must traverse varying workspaces and approach targets from diverse initial positions via tightly coupled locomotion and whole-body postures~\cite{liang2026humanoid}. This shift from fixed-base manipulation to mobile whole-body interaction introduces two bottlenecks: synthesis efficiency and demonstration reliability. First, scaling data generation to cover the vast space of global approach trajectories and local object interactions places substantially higher demands on synthesis efficiency. Second, ensuring physical and visual reliability remains challenging. Floating-base whole-body controllers must satisfy balance and contact constraints during reference tracking, which can introduce errors that disrupt intended physical interactions~\cite{xie2026ttco, zhao2025resmimic}. Meanwhile, posture variations shift the viewpoint of the head-mounted camera, frequently pushing task-relevant objects out of view. Therefore, effective data synthesis for humanoid loco-manipulation must simultaneously guarantee scalable generation, physical execution fidelity, and visual observability.

Beyond data scarcity, humanoid visuomotor policies relying solely on onboard cameras are constrained by limited embodied spatial reasoning~\cite{qu2026omnidpbeyondfovlargeworkspacehumanoid}. Specifically, while egocentric views capture the local surroundings, they offer severely restricted visibility of the robot's own articulated body. Although proprioception provides joint configurations, the corresponding kinematic geometry remains largely absent from the visual modality. Bridging this modality gap requires grounding proprioceptive body states within visual observations to reason effectively about body–environment spatial relationships. This capability is particularly critical for loco-manipulation, which demands tightly coordinated stance, torso, and arm motions throughout both target approach and object interaction.

To address these challenges, we introduce \textbf{OneExo}, a unified real-to-sim-to-real framework that couples scalable data synthesis with exocentric representation learning through a shared digital twin. Starting from a single real-world manipulation-only demonstration, we extract reusable object-centric interaction motions and construct a photorealistic, physically interactive digital twin by jointly reconstructing 3D Gaussian Splatting~\cite{kerbl3Dgaussians} representations and collision meshes. To scale this single demonstration into diverse loco-manipulation trajectories without redundant full-rollout generation, we propose \textbf{Coarse-Fine Loco-Manipulation Synthesis}. Specifically, we generate collision-free global locomotion trajectories across varied workspaces at the coarse scale, while densely augmenting object-centric interactions at the fine scale by resampling multiple target poses per locomotion rollout. To guarantee demonstration reliability, we combine execution-aware inverse kinematics, regularized by balance, posture, and field-of-view constraints, with closed-loop whole-body tracking, reducing tracking errors while preserving task-relevant visual observability.

Leveraging the shared digital twin, OneExo enhances whole-body spatial awareness through \textbf{Body-Anchored Cross-View Alignment (BACA)}. Specifically, we render visibility-aware exocentric targets from the digital twin by retaining only scene primitives and objects visible in the onboard camera, filtering out unobservable background regions. Using whole-body poses rendered from robot proprioception as explicit visual queries, BACA aggregates body-relevant scene features from egocentric views and aligns them with privileged exocentric representations. This exocentric imagination enables the policy to reason about full-body spatial relationships with the environment, overcoming egocentric observability limits while relying solely on onboard cameras and proprioception at deployment. We evaluate OneExo across four humanoid loco-manipulation tasks, synthesizing over 3,200 diverse demonstrations from just a single manipulation-only demonstration per task. GR00T-N1.7 fine-tuned exclusively on our synthetic data achieves zero-shot transfer to a physical Unitree G1 humanoid, while integrating BACA consistently boosts the performance of VLA policies in both simulation and real-world evaluations, validating our framework's effectiveness in spatial generalization and robust loco-manipulation.

Our main contributions are summarized as follows:

\begin{itemize}
    \item We present \textbf{OneExo}, a real-to-sim-to-real framework that enables scalable trajectory synthesis and exocentric representation learning via a shared digital twin, using only a single real-world manipulation demonstration per task.
    \item We propose \textbf{Coarse-Fine Loco-Manipulation Synthesis}, decoupling global locomotion from dense local interaction augmentation for efficient data generation, while preserving execution fidelity and visual observability via regularized kinematic optimization and closed-loop tracking.
    \item We introduce \textbf{Body-Anchored Cross-View Alignment (BACA)}, leveraging visibility-aware exocentric supervision with proprioception-rendered body queries to ground articulated geometry in visual features, enhancing whole-body spatial reasoning at deployment.
\end{itemize}

\section{Related Work}
\label{sec:related_work}

\subsection{Humanoid Whole-Body Control}
Early learning-based whole-body control (WBC) methods adopt decoupled architectures that independently control the upper and lower body, typically using manipulation policies for the upper body and RL-based locomotion controllers for the lower body~\cite{homie, li2025amo}. Subsequent works develop unified whole-body motion trackers to enable coordinated full-body control~\cite{he2024omnih2o, qi2026humanoid, sonic, liao2026supermimic, liao2026beyondmimic}. However, unified trackers still face tracking error~\cite{xie2026ttco}, particularly when the reference motions do not sufficiently consider kinematic feasibility. In our work, we incorporate additional physical constraints into our pipeline, ensuring stable tracking of the generated trajectories.

\subsection{Visuomotor Policies for Humanoid Loco-manipulation}
Recent Vision-Language-Action (VLA) models and World Action Models (WAMs) leverage visual observations and semantic understanding to generate whole-body actions for autonomous humanoid loco-manipulation~\cite{wei2026psi0, zheng2026motionwam, shi2026egohumanoid, jiang2025wholebodyvla, chen2026egohumanoidv2}. Beyond robot demonstrations, several works exploit action-free egocentric human videos~\cite{shi2026egohumanoid, ma2026openhumanwam, chen2026egohumanoidv2}, while OpenHLM co-trains with manipulation-only and loco-manipulation data~\cite{hu2026openhlm}. More recently, $\omega$-0~\cite{li2026omega0} incorporates exocentric views and human visual-motion priors. However, grounding proprioception in egocentric vision for body–environment spatial reasoning remains underexplored. BACA addresses this via proprioception-rendered body queries and privileged third-person supervision, equipping policies with body-aware exocentric representations.

\begin{figure*}[t!]
    \centering
    \includegraphics[width=\textwidth]{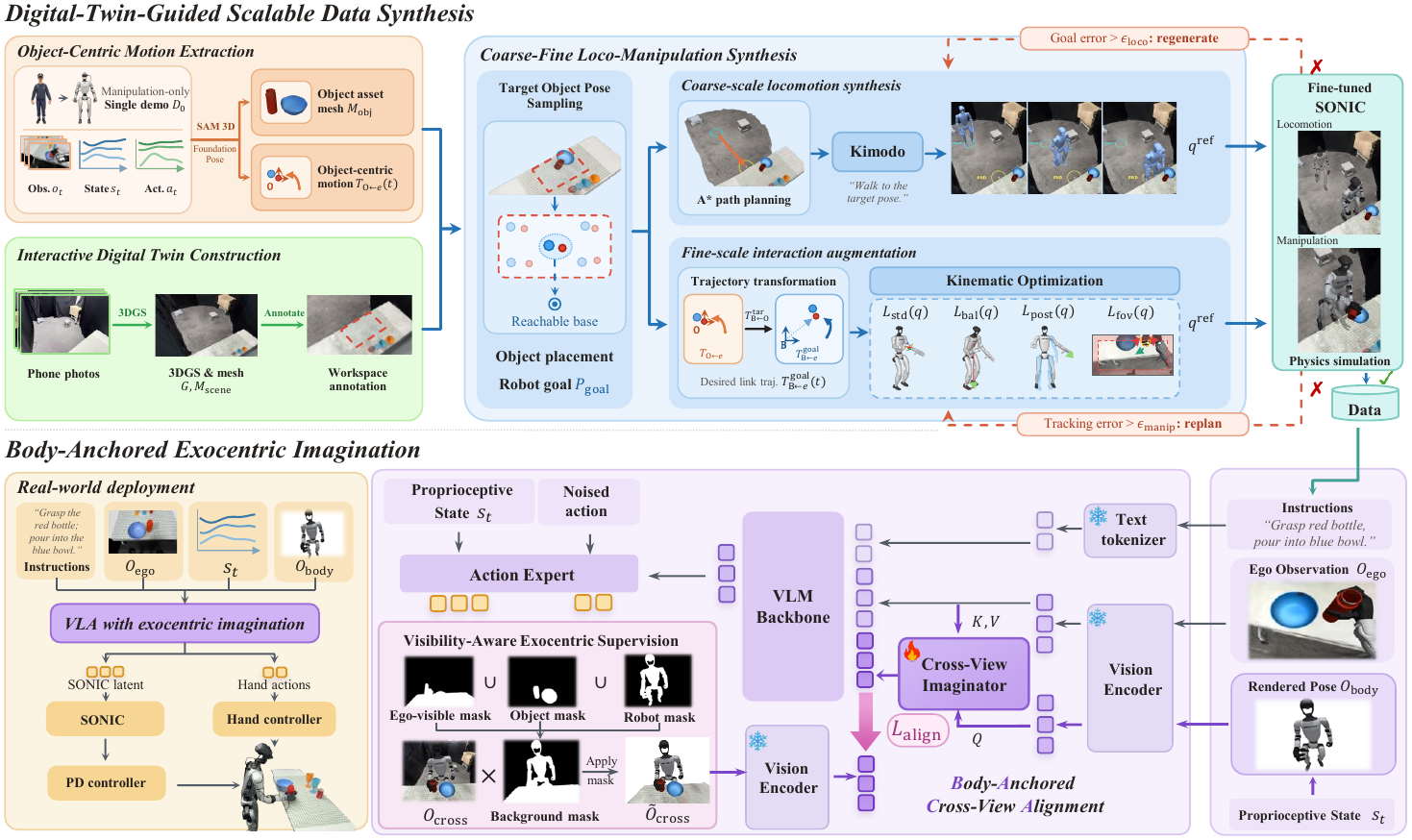}
    \vspace{-15pt}
    \caption{\textbf{Overview of the OneExo framework.} \textbf{Upper row}: Given a single manipulation-only demonstration $\mathcal{D}_0$, our pipeline extracts object-centric motions, constructs an interactive 3DGS digital twin, and performs coarse-fine loco-manipulation synthesis with physics-based verification to generate spatially diverse trajectories. \textbf{Lower row}: BACA learns a body-anchored exocentric representation with privileged visibility-masked supervision and integrates it into VLA policy learning, enabling generalizable loco-manipulation using only onboard sensors at deployment.}
    \label{fig:method}
\end{figure*}

\subsection{Humanoid Loco-manipulation Data Synthesis}
Given the high cost of real-world collection, recent works synthesize humanoid loco-manipulation data in simulation by extending demonstrations via decoupled WBC~\cite{lin2026humanoidmimicgen, fu2026demohlm}, retargeting generated human motions~\cite{xie2026grail}, or collecting RL rollouts~\cite{he2026viral, rayyan2026fetchman}. Others adapt tabletop real-to-sim-to-real pipelines~\cite{qureshi2024splatsim, wu2025rlgsbridge, han2026re3sim, jiang2026gsworld} to augment humanoid demonstrations~\cite{wang2026vlk, kim2026legs, yang2026zerohlm}. However, expanding spatial coverage from minimal data while preserving precise interactions and reliable whole-body execution remains challenging. Through Coarse-Fine Synthesis, we generate spatially diverse trajectories from one real manipulation-only demonstration.

\section{Method}
\label{sec:method}
\subsection{OneExo Framework}
\label{sec:framework}

\paragraph{Problem Formulation.}
Given a single manipulation-only demonstration $\mathcal{D}_0$, our objective is to synthesize a spatially diverse dataset $\mathcal{D}=\{\mathcal{D}_i\}_{i=1}^{N}$ of whole-body loco-manipulation trajectories, where each trajectory $\mathcal{D}_i=\{(o_t^i,s_t^i,a_t^i)\}_{t=0}^{T_i-1}$ consists of visual observations, proprioceptive states, and corresponding actions. Using $\mathcal{D}$, we learn a VLA policy $\pi_\theta$ equipped with body-anchored exocentric imagination. At deployment, the policy relies solely on onboard egocentric observations $\mathcal{O}_{ego}$, proprioceptive states $\mathcal{S}$, and language instructions $\mathcal{L}$ to predict an action chunk $\mathcal{A}=(\mathcal{A}_{\textit{body}},\mathcal{A}_{\textit{hand}})$:
\begin{equation}
\mathcal{A}=\pi_\theta(\mathcal{O}_{ego},\mathcal{S},\mathcal{L}).
\label{eq}
\end{equation}
Here, $\mathcal{A}_{\textit{body}}$ denotes high-level latent commands that are then decoded by SONIC~\cite{sonic} to drive 29-DoF whole-body joints, while $\mathcal{A}_{\textit{hand}}$ specifies 2D hand open/close actions via a low-level controller.

\paragraph{Framework Overview.}
As illustrated in Fig.~\ref{fig:method}, OneExo addresses scalable data synthesis and body-aware spatial reasoning through two tightly coupled components. First, to synthesize spatially diverse and physically executable loco-manipulation data from a single demonstration, we extract reusable object-centric interaction motions and construct an interactive digital twin. Within this twin, we relocate and augment these motions across feasible workspaces via coarse-fine synthesis, while execution-aware optimization ensures physical trackability and visual observability (Sec.~\ref{data_gen}). Second, to overcome the limited whole-body spatial context of egocentric perception, we introduce Body-Anchored Cross-View Alignment (BACA), which learns exocentric representations through proprioception-grounded cross-view alignment under privileged supervision. Integrating these imagined representations into a VLA policy enables generalizable loco-manipulation using solely onboard observations and proprioception at deployment (Sec.~\ref{sec:vla_with_exo}).

\subsection{Digital-Twin-Guided Scalable Data Synthesis}
\label{data_gen}
In this section, we present a digital-twin-guided synthesis pipeline that expands a single manipulation-only demonstration into spatially diverse loco-manipulation trajectories. Our key insight is to exploit the inherent asymmetry between locomotion and manipulation: locomotion requires large-scale spatial navigation, whereas manipulation demands fine-grained interaction within localized workspaces. Accordingly, we decouple reusable object-centric motions from global robot configurations, construct a unified digital twin for physically grounded synthesis, and adopt a coarse-fine strategy to scale both locomotion and interaction diversity.
\paragraph{Object-Centric Motion Extraction.}
Given the difficulty of synthesizing contact-rich
manipulation from scratch, we extract object-centric
motions from a single demonstration $\mathcal{D}_0$,
preserving fine-grained interaction priors while
decoupling them from the original global coordinates.
Specifically, we partition $\mathcal{D}_0$ into
manipulation segments, each associating a target
object with a set of task-relevant robot links
$\mathcal{E}$, including the hands and ankles.
At the initial frame of each segment, we segment the
target object using SAM~3~\cite{carion2026sam3}, reconstruct
its 3D asset via SAM~3D~\cite{chen2026sam3d}, and estimate
its 6D pose in the camera frame using
FoundationPose~\cite{wen2024foundationpose}.
Transforming this estimate via camera extrinsics into the robot base frame $\mathcal{B}$ yields the initial object pose
$\mathcal{T}_{\mathcal{B}\leftarrow\mathcal{O}}$.
Combined with the link poses
$\mathcal{T}_{\mathcal{B}\leftarrow e}(t)$
via forward kinematics, we formulate the reusable object-centric trajectory as:
\begin{equation}
\mathcal{T}_{\mathcal{O}\leftarrow e}(t)
=
\left(
\mathcal{T}_{\mathcal{B}\leftarrow\mathcal{O}}
\right)^{-1}
\mathcal{T}_{\mathcal{B}\leftarrow e}(t),
\qquad e\in\mathcal{E}.
\label{eq:object_centric_motion}
\end{equation}
This coordinate-invariant formulation preserves the relative contact and spatial geometry between task-relevant links and the target object, allowing the extracted skills to be seamlessly retargeted to novel object placements.

\paragraph{Interactive Digital Twin Construction.} Retargeting object-centric motions across novel viewpoints and contact configurations requires a digital twin coupling photorealistic rendering with physics simulation. Following DN-Splatter~\cite{turkulainen2025dn}, we jointly reconstruct a spatially aligned 3D Gaussian Splatting (3DGS) representation $\mathcal{G}$ for visual appearance and a surface mesh $\mathcal{M}_{\textit{scene}}$ for collision and contact resolution. Within this unified environment, physics simulation directly records proprioceptive states $s_t^i$ and actions $a_t^i$, while depth-aware compositing of the 3DGS background, reconstructed object assets, and robot mesh renders photorealistic observations $o_t^i$. Then, we annotate feasible workspaces for each manipulation segment to define spatial sampling domains for subsequent loco-manipulation synthesis.

\paragraph{Coarse-Fine Loco-Manipulation Synthesis.} To enable efficient synthesis of spatially diverse loco-manipulation data, we exploit the inherent asymmetry between global locomotion and local manipulation, decomposing trajectory generation into coarse-scale locomotion synthesis and fine-scale interaction augmentation. \textbf{\textit{i) Coarse-scale locomotion synthesis:}} For an upcoming manipulation segment, we sample a target object pose within its feasible workspace and evaluate reachability under $\mathcal{T}_{\mathcal{O}\leftarrow e}(t)$ to determine a feasible robot goal position $\mathcal{P}_{goal}$. Starting from a randomized initial state or the terminal state of the preceding manipulation phase, we plan a collision-free $A^*$ path to the goal position, which conditions a Text-to-Motion model~\cite{kimodo} to generate a whole-body locomotion reference. A fine-tuned SONIC controller tracks this reference under closed-loop replanning until reaching $\mathcal{P}_{goal}$ within tolerance $\epsilon_{loco}$.
\textbf{\textit{ii) Fine-scale interaction augmentation:}} Upon reaching the workspace, we map the extracted object-centric motions into the current base frame for a sampled target pose $\mathcal{T}_{\mathcal{B}\leftarrow\mathcal{O}}^{\textit{tar}}$, obtaining desired link trajectories $\mathcal{T}_{\mathcal{B}\leftarrow e}^{\textit{goal}}(t)=\mathcal{T}_{\mathcal{B}\leftarrow\mathcal{O}}^{\textit{tar}}\mathcal{T}_{\mathcal{O}\leftarrow e}(t)$. Whole-body interaction references are then synthesized via motion-planned approach and frame-wise inverse kinematics (IK). To ensure physical trackability and visual observability, we augment the optimization objective $\mathcal{L}_{\textit{std}}$ with three regularization terms: a balance cost $\mathcal{L}_{\textit{bal}}$ constraining the horizontal projection of the upper-body center of mass within a radius $r$ of the support feet; a group-wise posture cost $\mathcal{L}_{\textit{post}}$ penalizing joint deviations weighted by their relevance to $\mathcal{E}$; and a field-of-view cost $\mathcal{L}_{\textit{fov}}$ keeping task-relevant links and the target bounding box within image margins:
\begin{equation}
\begin{aligned}
    q^* = \arg\min_{q \in \mathcal{Q}} \; & \mathcal{L}_{\textit{std}}(q) + \lambda_{\textit{bal}} \mathcal{L}_{\textit{bal}}(q) \\
    & + \lambda_{\textit{post}} \mathcal{L}_{\textit{post}}(q) + \lambda_{\textit{fov}} \mathcal{L}_{\textit{fov}}(q),
\end{aligned}
\label{eq:ik_opt}
\end{equation}
where $\mathcal{Q}$ is the feasible joint space (detailed formulations in Sec.~\ref{app:kinematic_constraints}). SONIC executes the optimized references under closed-loop replanning until task-relevant links converge within $\epsilon_{\textit{manip}}$. Finally, to enrich contact-rich interaction diversity without redundant locomotion rollouts, we resample target object poses $M$ times per locomotion trajectory to synthesize multiple manipulation episodes.

\subsection{Body-Anchored Exocentric Imagination}
\label{sec:vla_with_exo}

To enhance egocentric VLA policies with whole-body spatial context, we introduce body-anchored cross-view alignment (BACA). We build BACA upon the pretrained GR00T-N1.7~\cite{bjorck2025gr00t} VLA backbone to equip egocentric policies with whole-body spatial awareness in this work. Reusing its visual encoder, BACA learns to infer exocentric robot-scene priors from onboard images and proprioception, guided by privileged supervision from the shared digital twin.

\paragraph{Visibility-Aware Exocentric Supervision.}
To construct spatially grounded supervision, we attach a robot-centric virtual camera to the digital twin, which tracks the robot base and renders an exocentric observation $\mathcal{O}_{\textit{cross}}$. However, raw exocentric renderings include background regions outside the egocentric field of view $\mathcal{O}_{\textit{ego}}$, introducing uninferable supervision signals at deployment. To avoid supervising inherently unpredictable content, we construct an egocentric visibility mask over the 3D Gaussian scene primitives to retain only regions observable in $\mathcal{O}_{\textit{ego}}$. We then apply this mask to $\mathcal{O}_{\textit{cross}}$, while preserving the complete robot mesh $\mathcal{M}_{\textit{robot}}$ and egocentrically visible object meshes $\mathcal{M}_{\textit{obj}}$, yielding a visibility-aware target $\tilde{\mathcal{O}}_{\textit{cross}}$. We then extract the privileged exocentric feature using the GR00T visual encoder $\mathbf{E}$~\cite{bai2025qwen3vl} for cross-view supervision: $\mathbf{z}_{\textit{cross}}=\mathbf{E}(\tilde{\mathcal{O}}_{\textit{cross}})$.

\paragraph{Body-Anchored Cross-View Alignment.}
To ground egocentric scene features in the articulated geometry of the robot, we leverage proprioception to construct an explicit visual anchor. At each timestep, we render the robot mesh $\mathcal{M}_{\textit{robot}}$ from the virtual camera using the current joint configuration $q_t$ obtained from the proprioceptive state $s_t$, producing a whole-body pose image $\mathcal{O}_{\textit{body}}$. Using the same vision encoder $\mathbf{E}$ of GR00T-N1.7, we extract body features $\mathbf{z}_{\textit{body}}=\mathbf{E}(\mathcal{O}_{\textit{body}})$ and egocentric scene features $\mathbf{z}_{\textit{ego}}=\mathbf{E}(\mathcal{O}_{\textit{ego}})$.
We then introduce a \textit{Cross-View Imaginator}, which uses $\mathbf{z}_{\textit{body}}$ as queries and $\mathbf{z}_{\textit{ego}}$ as keys and values. Through $L$ alternating self-attention and cross-attention blocks, it aggregates body-relevant scene features onto the body queries to predict the exocentric representation $\hat{\mathbf{z}}_{\textit{cross}}$ ($L$=2). During training, we align the predicted representation with the privileged target $\mathbf{z}_{\textit{cross}}$ using a combination of feature regression and cosine similarity:
\begin{equation}
\begin{aligned}
\mathcal{L}_{\textit{align}}
=&\lambda_1
\mathcal{L}_{\textit{SmoothL1}}
(\hat{\mathbf{z}}_{\textit{cross}},
\mathbf{z}_{\textit{cross}})\\
&+\lambda_2
\mathcal{L}_{\textit{cos}}
(\hat{\mathbf{z}}_{\textit{cross}},
\mathbf{z}_{\textit{cross}}),
\end{aligned}
\label{eq:alignment_loss}
\end{equation}
where $\lambda_1 = 1.0,  \lambda_2=0.1$.

\begin{table*}[!t]
    \centering
    \begin{minipage}[t]{0.48\textwidth}
        \vspace{0pt}
        \centering
        \caption{Time breakdown in minutes for obtaining training data, excluding reusable digital-twin reconstruction time.}
        \label{tab:data_efficiency}
        \small
        \setlength{\tabcolsep}{4pt}
        \renewcommand{\arraystretch}{1.12}
        \begin{tabular*}{\linewidth}{@{\extracolsep{\fill}}lccc@{}}
            \toprule
            Training data & \shortstack{Human\\Effort} & \shortstack{Machine\\Runtime} & \shortstack{Total\\Time} \\
            \midrule
            Real-100 & 112 & --  & 112 \\
            Sim-100  & 10  & 49  & 59  \\
            Sim-800  & 10  & 488 & 498 \\
            \bottomrule
        \end{tabular*}
    \end{minipage}\hfill
    \begin{minipage}[t]{0.48\textwidth}
        \vspace{0pt}
        \centering
        \caption{Ablation study on kinematic optimization constraints for generating Sim-800 across four tasks.}
        \label{tab:abl_gen}
        \small
        \setlength{\tabcolsep}{4pt}
        \setlength{\aboverulesep}{0pt}
        \setlength{\belowrulesep}{0pt}
        \setlength{\extrarowheight}{1.2pt}
        \renewcommand{\arraystretch}{1.05}
        \begin{tabularx}{\linewidth}{>{\centering\arraybackslash}X|>{\centering\arraybackslash}X|>{\centering\arraybackslash}X|c}
            \toprule
            Balance & Posture & FOV & Success (\%) \\
            \midrule
            $\times$     & $\times$     & $\times$     & \cellcolor{gray!15}50.00\phantom{\,($\uparrow$\,00.00)} \\
            $\checkmark$ & $\times$     & $\times$     & \cellcolor{gray!15}58.67\,(\textcolor{green!50!black}{$\uparrow$\,\phantom{0}8.67}) \\
            $\checkmark$ & $\checkmark$ & $\times$     & \cellcolor{gray!15}71.49\,(\textcolor{green!50!black}{$\uparrow$\,21.49}) \\
            $\checkmark$ & $\checkmark$ & $\checkmark$ & \cellcolor{gray!15}\textbf{75.39}\,(\textcolor{green!50!black}{$\uparrow$\,25.39}) \\
            \bottomrule
        \end{tabularx}
    \end{minipage}
\end{table*}

\begin{table*}[!t]
    \centering
    \caption{Real-world success rates over 20 trials for GR00T fine-tuned on real and synthetic training data across four tasks.}
    \label{tab:policy_with_thesis}
    \small
    \setlength{\tabcolsep}{3pt}
    \begingroup
    \renewcommand{\arraystretch}{1.15}
    \begin{tabular*}{\textwidth}{@{\extracolsep{\fill}}l*{5}{c}@{}}
        \toprule
        Training data & Pick and place & Water pouring & Trash throwing & Ball kicking & Avg. SR (\%) \\
        \midrule
        \rule[-4pt]{0pt}{15pt}Real-100 & 7/20 & 8/20  & 7/20 & 9/20  & 38.75 \\
        \rule[-4pt]{0pt}{15pt}Sim-100 & 7/20 & 7/20  & 6/20   & 8/20  & 35.00 \\
        \rule[-4pt]{0pt}{15pt}Sim-800 & \textbf{9/20} & \textbf{12/20} & \textbf{11/20}   & \textbf{13/20} & \textbf{56.25} \\
        \bottomrule
    \end{tabular*}
    \par\endgroup
\end{table*}

\paragraph{Policy Learning and Deployment.}
The imagined exocentric representation $\hat{z}_{\textit{cross}}$ is concatenated with $z_{\textit{ego}}$ and tokenized language instructions, then fed into the VLM backbone~\cite{bai2025qwen3vl} of GR00T-N1.7 to produce unified multimodal policy features. Conditioned on these features and the proprioceptive state $s_t$, an action expert takes noised action chunks as input and learns to predict continuous action chunks $\mathcal{A}_t=(\mathcal{A}_t^{\textit{body}},\mathcal{A}_t^{\textit{hand}})$ through flow matching. The overall training objective is
\begin{equation}
\mathcal{L}_{\textit{total}}
=
w_{\textit{fm}}\mathcal{L}_{\textit{fm}}
+
w_{\textit{align}}\mathcal{L}_{\textit{align}},
\label{eq:total_loss}
\end{equation}
where we set $w_{\textit{fm}}=1.0$ and $w_{\textit{align}}=0.5$ to balance action generation and cross-view representation alignment. During training, both the tokenizer and visual encoder remain frozen. At execution time, the predicted body latent commands are decoded by the frozen SONIC decoder, while hand actions are carried out by a low-level hand controller.
During deployment, the privileged exocentric target is no longer needed, as the whole-body pose image $\mathcal{O}_{\textit{body}}$ is rendered directly from current proprioceptive configurations using the robot mesh and fixed virtual-camera parameters. Thus, BACA's Cross-View Imaginator reconstructs exocentric representations solely from onboard egocentric observations and proprioception without requiring external third-person cameras.

\section{Experiments}
\label{sec:exp}
Our experiments aim to answer three key questions:
\begin{itemize}
\item \textbf{Q1: Synthesis Efficiency and Execution Fidelity.} How much human effort does our synthesis pipeline save compared to real-world teleoperation, and how do our regularized optimization constraints contribute to generating physically trackable, visually observable trajectories? (Sec.~\ref{sec:exp_data})
\item \textbf{Q2: Data Scaling and Generalization.} Can policies trained exclusively on our synthetic data achieve zero-shot real-world transfer, and how do dataset scale and asymmetric locomotion-manipulation ratios affect in-domain performance and out-of-distribution (OOD) generalization? (Sec.~\ref{sec:exp_sim2real})
\item \textbf{Q3: Exocentric Imagination's Gain.} To what extent does BACA enhance humanoid loco-manipulation performance, and can it faithfully infer exocentric representations from onboard observations alone at deployment? (Sec.~\ref{sec:exp_policy})
\end{itemize}

\subsection{Experimental Setup}
\paragraph{Hardware and Tasks.} We conduct real-world experiments on a Unitree G1 humanoid robot equipped with a head-mounted ZED Mini stereo camera for wide-field egocentric perception. Real-world demonstrations are collected via PICO teleoperation using SONIC as the unified whole-body controller. We evaluate our framework across four loco-manipulation tasks requiring diverse whole-body coordination: \textbf{\textit{(i) Pick and place}}: the robot walks to table A to pick up a mustard bottle and places it into a box on a lower table B;
\textbf{\textit{(ii) Water pouring}}: the robot walks to table B and pours water from a bottle into a bowl;
\textbf{\textit{(iii) Trash throwing}}: the robot walks to table B, picks up trash, and throws it into a rubbish bin behind it;
and \textbf{\textit{(iv) Ball kicking}}: the robot approaches a soccer ball and kicks it forward with its right foot. All tasks require avoiding ground-level obstacles during navigation.

\paragraph{Dataset Construction.}
For each task, we curate three datasets varying in data source and scale. First, we collect 100 real-world demonstrations via teleoperation, denoted as \textbf{Real-100}. Starting from a single real-world demonstration, our synthesis pipeline generates 800 diverse trajectories within the same workspace domain on a single NVIDIA RTX 5090, forming \textbf{Sim-800}. We further randomly sample 100 trajectories from Sim-800 to construct \textbf{Sim-100}.

\paragraph{Policy Backbones and Implementation Details.}
We adopt two representative humanoid VLA architectures, the generalist GR00T-N1.7~\cite{bjorck2025gr00t} and the humanoid-specific $\Psi_0$~\cite{wei2026psi0}, as both base backbones for BACA and comparison baselines. All policies are fine-tuned on 4 NVIDIA H100 GPUs (80GB), while real-time deployment of both the VLA policy and the SONIC controller runs on a single RTX 4090.

\begin{figure*}[!t]
    \centering
    \includegraphics[width=\textwidth]{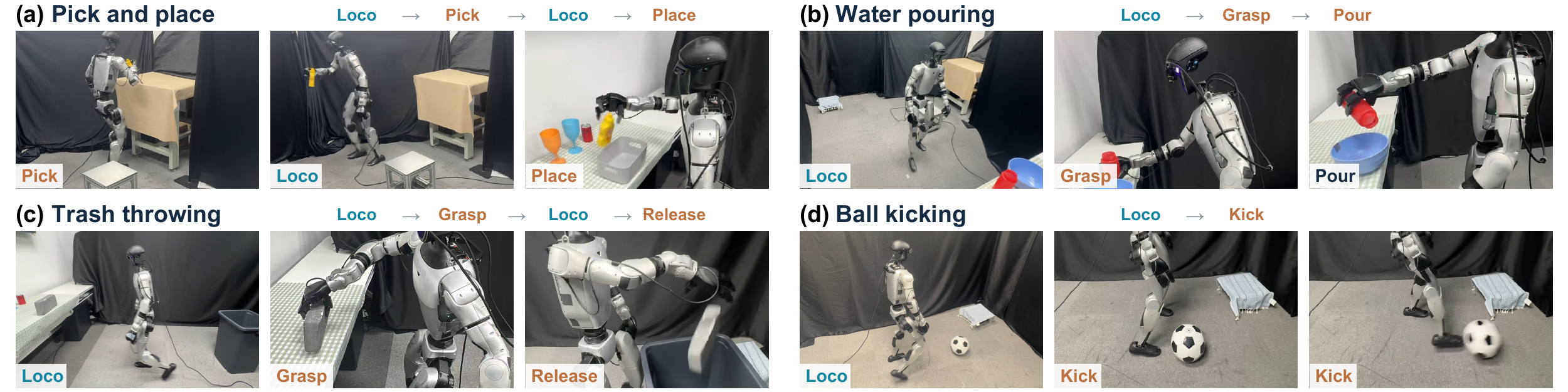}
    \caption{\textbf{Real-World Execution of Four Loco-Manipulation Tasks.} We validate OneExo on (a) pick-and-place, (b) water pouring, (c) trash throwing, and (d) ball kicking, demonstrating its adaptability across workspaces and whole-body coordination.}
    \label{fig:realworld_task_setup}
\end{figure*}

\subsection{Synthesis Efficiency and Execution Fidelity}
\label{sec:exp_data}

\paragraph{Generation Efficiency.}
Table~\ref{tab:data_efficiency} compares the average human effort, machine runtime, and total acquisition time across the three datasets. At the 100-trajectory scale, collecting Real-100 demands 112 minutes of continuous human labor, whereas our pipeline requires only 10 minutes of human effort to collect the single demonstration $\mathcal{D}_0$ and annotate workspaces, reducing human labor by \textbf{91\%} and total acquisition time by nearly \textbf{50\%}. More importantly, scaling to Sim-800 requires \textbf{zero additional human effort}, showing that OneExo shifts the data-scaling bottleneck from labor-intensive teleoperation to parallelizable offline computation.

\paragraph{Effect of Synthesis Constraints.}
We further evaluate our regularized optimization constraints via a cumulative ablation averaged across all four tasks (Table~\ref{tab:abl_gen}), where success requires completing the task while keeping the manipulated object within the egocentric field of view. Using only the standard objective $\mathcal{L}_{\textit{std}}$ yields a 50\% success rate, as unconstrained joints often drift into unstable configurations and cause SONIC tracking failures. Adding the balance cost $\mathcal{L}_{\textit{bal}}$ improves success by preserving upper-body stability, while incorporating the group-wise posture cost $\mathcal{L}_{\textit{post}}$ delivers the largest gain (12.82\%) by suppressing unnatural joint deviations to keep motions within SONIC's trackable distribution. Finally, integrating the field-of-view cost $\mathcal{L}_{\textit{fov}}$ reaches a 75.39\% success rate by keeping task-relevant links and target objects within safe image margins to prevent out-of-view failures.

\subsection{Sim-to-Real Transfer and Data Scaling}
\label{sec:exp_sim2real}
\paragraph{Data Scaling and Zero-Shot Transfer.}
To answer Q2, we fine-tune GR00T-N1.7 across three datasets and evaluate each policy over 20 real-world trials per task, pairing 5 target object placements with 4 initial robot positions. As shown in Table~\ref{tab:policy_with_thesis}, at the 100-trajectory scale, Sim-100 achieves an average success rate of 35.00\%, closely matching the 38.75\% of Real-100. This narrow gap confirms that our digital-twin-guided synthesis provides high visual and physical fidelity for zero-shot sim-to-real transfer. Moreover, scaling synthetic data to 800 trajectories boosts the average success rate to 56.25\%, outperforming Real-100 by 17.50\% across all tasks. These gains demonstrate that our pipeline effectively densifies spatial coverage and unlocks scalable policy learning without additional real-world data collection.
\begin{table}[!t]
    \centering
    \caption{OOD generalization (\textbf{spatial}: ball kicking, \textbf{visual}: water pouring) comparison of GR00T-N1.7 fine-tuned on Real-100 versus Sim-800 over 15 trials per task. }
    \label{tab:data_generalization}
    \small
    \setlength{\tabcolsep}{4pt}
    \begin{tabular*}{\columnwidth}{@{\extracolsep{\fill}}lcc@{}}
        \toprule
        Training data & Ball kicking & Water pouring \\
        \midrule
        Real-100 & 5/15 & 6/15 \\
        Sim-800 & 8/15 & 8/15 \\
        \bottomrule
    \end{tabular*}
\end{table}

\begin{table}[!t]
    \centering
    \caption{Real-world water-pouring performance of GR00T under different locomotion-to-manipulation data ratios. Results show success and failure counts across phases over 20 trials.}
    \label{tab:data_ratio}
    \small
    \setlength{\tabcolsep}{3pt}
    \begin{tabular*}{\columnwidth}{@{\extracolsep{\fill}}cccc@{}}
        \toprule
        Loco.: manip. & SR & Fail in locomotion & Fail in manipulation \\
        \midrule
        $4{:}1$ & 9/20     & 2/20 & 9/20 \\
        $1{:}1$ & 12/20    & 4/20 & 4/20 \\
        $1{:}4$ & 12/20    &  4/20 & 4/20 \\
        $1{:}8$ & 8/20    & 11/20 & 1/20 \\
        \bottomrule
    \end{tabular*}
\end{table}

\paragraph{Out-of-Distribution Generalization.}
We further evaluate whether data scaling improves out-of-distribution (OOD) generalization on \textit{Ball Kicking} and \textit{Water Pouring}.  For \textit{Ball Kicking}, both the robot and the target ball are initialized outside the training workspace, introducing unseen spatial configurations. For \textit{Water Pouring}, we replace the training tablecloth with unseen colors to evaluate robustness to appearance shifts. As reported in Table~\ref{tab:data_generalization}, Sim-800 achieves 8/15 successful trials on both tasks, outperforming Real-100, which achieves 5/15 and 6/15, respectively. These gains, achieved without additional real-world demonstrations, highlight the role of diverse synthetic interactions in improving robustness to unseen spatial layouts and visual appearances.

\paragraph{Asymmetric Locomotion-Manipulation Ratio.} To examine the impact of asymmetric data composition, we evaluate four Sim-800 variants on \textit{Water Pouring} with locomotion-to-manipulation ratios ranging from $4{:}1$ to $1{:}8$ (construction details in Sec.~\ref{app:ratio_datasets}). As shown in Table~\ref{tab:data_ratio}, the $1{:}4$ ratio matches the peak success rate of $1{:}1$ without degrading navigation reliability. Conversely, skewing the ratio toward locomotion ($4{:}1$) restricts local interaction diversity and incurs 9 manipulation failures, whereas pushing it to $1{:}8$ provides insufficient global spatial coverage and raises locomotion failures to 11. These results confirm that contact-rich manipulation demands greater trajectory diversity than global locomotion, motivating our default $1{:}4$ synthesis ratio.

\begin{figure*}[!t]
    \centering
    \vspace{-3pt}
    \includegraphics[width=1\linewidth]{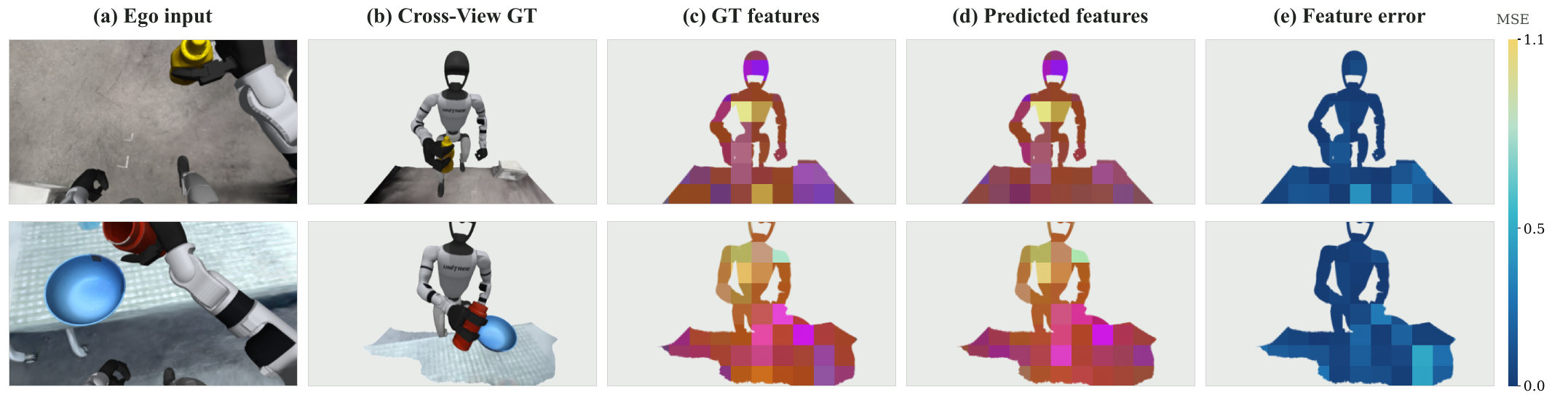}
    \vspace{-20pt}
    \caption{Qualitative comparison of visibility-masked ground-truth and cross-view imaginator predicted exocentric features via 3-component PCA visualization, along with the corresponding MSE  map.}
    \label{fig:baca_reconstruction}
\end{figure*}

\subsection{Effectiveness of Exocentric Imagination}
\label{sec:exp_policy}
To answer Q3, we evaluate BACA in terms of policy performance and exocentric representation reconstruction.

\begin{figure}[!t]
    \centering
    \includegraphics[width=1\linewidth]{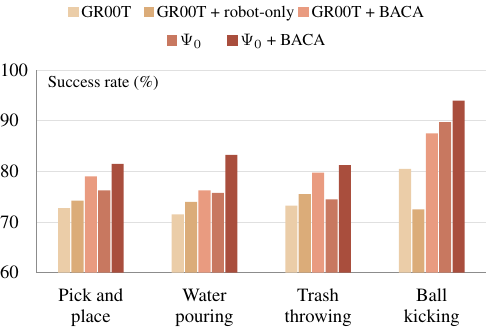}
    \caption{Model performance in the digital twin. Each task is evaluated across 20 starting points and 20 object placements, totaling 400 trials. Entries report task success rates (\%).}
    \label{fig:bcca_sim}
\end{figure}

\begin{table}[!t]
    \centering
    \caption{Real-world success rates of GR00T with and without BACA across four tasks over 20 trials per task.}
    \label{tab:baca_real}
    \small
    \setlength{\tabcolsep}{3pt}
    \begin{tabular*}{\columnwidth}{@{\extracolsep{\fill}}lcccc@{}}
        \toprule
        Model & \shortstack{Pick and\\place} & \shortstack{Water\\pouring} & \shortstack{Trash\\throwing} & \shortstack{Ball\\kicking} \\
        \midrule
        GR00T        & 9/20  & 12/20 & 11/20 & 13/20 \\
        GR00T + \textbf{BACA} & \textbf{12/20} & \textbf{14/20} & \textbf{14/20} & \textbf{16/20} \\
        \bottomrule
    \end{tabular*}
\end{table}

\paragraph{Policy Performance and Backbone Generality.}
We first integrate BACA into our GR00T-based policy and evaluate its performance in simulation and real-world deployment. To examine its generality, we further transfer BACA to the distinct $\Psi_0$ architecture.  For simulation, we construct $400$ trials by combining 20 object placements with 20 initial robot positions. As shown in Fig.~\ref{fig:bcca_sim}, augmenting GR00T with rendered pose observations alone improves the first three tasks but degrades \textit{Ball Kicking}, indicating that pose cues without scene-aware spatial grounding provide insufficient context for reliable decision-making. In contrast, BACA consistently improves performance across all tasks, yielding average gains of 6.1\% for GR00T and 5.9\% for $\Psi_0$. Real-world results further validate these gains. As shown in Table~\ref{tab:baca_real}, BACA improves GR00T by 10--15\% across tasks, raising the overall average from 56.25\% to 70\%. Additional real-world experiment in Sec.~\ref{app:baca_psi0} confirms the effectiveness of our BACA design on $\Psi_0$. These results demonstrate consistent benefits across VLA backbones.

\begin{table}[!t]
    \centering
    \caption{Spatial generalization success rates (\%) of GR00T and $\Psi_0$ with and without BACA under OOD placements (400 trials/task).}
    \label{tab:baca_gen}
    \small
    \setlength{\tabcolsep}{2.2pt}
    \begin{tabularx}{\columnwidth}{@{}>{\raggedright\arraybackslash}Xccc@{}}
        \toprule
        Model & Pick and place & Water pouring & Avg. SR (\%) \\
        \midrule
        GR00T & 39.50 & 43.25 & 41.38 \\
        \rowcolor{gray!15}
        GR00T + \textbf{BACA} & \textbf{44.25} & \textbf{48.25} & \textbf{46.25} \\
        \addlinespace[2pt]
        $\Psi_0$ & 37.75 & 47.00 & 42.38 \\
        \rowcolor{gray!15}
        $\Psi_0$ + \textbf{BACA} & \textbf{41.50} & \textbf{51.75} & \textbf{46.63} \\
        \bottomrule
    \end{tabularx}
\end{table}

\begin{table}[!t]
    \centering
    \caption{Quantitative evaluation of BACA's cross-task masked exocentric latent reconstruction in the digital twin.}
    \label{tab:baca_recon1}
    \small
    \begin{tabularx}{\linewidth}{>{\centering\arraybackslash}X >{\centering\arraybackslash}X}
        \toprule
        Cosine similarity $\uparrow$ & MSE $\downarrow$ \\
        \midrule
        0.9035 & 0.0769 \\
        \bottomrule
    \end{tabularx}
\end{table}

\paragraph{Improvement of Generalization.} To evaluate whether BACA improves spatial generalization, we construct an OOD test set in the digital twin on the \textit{Water pouring} and \textit{Pick and place} tasks. Specifically, we expand the original object workspace outward by 5~cm and sample $20$ new object placement configurations exclusively within this newly expanded outer region, excluding the original domain. Combining these $20$ unseen placements with the $20$ robot starting positions yields $400$ test cases per task. Following the same simulation evaluation protocol, we evaluate both GR00T-N1.7 and $\Psi_0$, with and without BACA, on this expanded test set. As shown in Table~\ref{tab:baca_gen}, integrating BACA consistently improves success rates across both VLA backbones under OOD object placements, demonstrating stronger spatial generalization.

\paragraph{Exocentric Representation Reconstruction.}
We assess BACA's ability to infer exocentric representations from onboard observations by comparing predicted features against digital-twin ground truth under the visibility mask. The three-component PCA visualization in Figure~\ref{fig:baca_reconstruction} and quantitative evaluation in Table~\ref{tab:baca_recon1} confirm the spatial correspondence between predicted and ground-truth features, demonstrating effective exocentric representation reconstruction without external cameras at deployment.

\section{Conclusion}
\label{sec:conclusion}

In this work, we present \textbf{OneExo}, a real-to-sim-to-real framework for generalizable humanoid loco-manipulation from one real-world manipulation-only demonstration. Built upon a shared digital twin, OneExo unifies scalable interaction synthesis with exocentric representation learning. Our coarse-fine synthesis strategy expands object-centric motions across diverse locomotion trajectories while preserving execution fidelity and visual observability. Furthermore, we propose body-anchored cross-view alignment to enable body-aware exocentric imagination, allowing policies to reason about whole-body spatial relationships using only onboard observations at deployment. Experiments across four real-world tasks demonstrate that OneExo synthesizes over 3,200 demonstrations and enables zero-shot sim-to-real transfer, with GR00T-N1.7 outperforming limited-real-data baselines by 17.5\%. BACA further consistently improves VLA performance across simulation and real-world deployments. These results highlight the potential of our framework  for scalable and generalizable humanoid loco-manipulation.

\section{LLM Usage Statement}
\label{sec:llm}
OpenAI ChatGPT and Google Gemini assisted with code development, language editing of the manuscript, and preparation of figures and charts. The authors take full responsibility for all content and results presented in this work.

{
    \small
    \bibliographystyle{ieeenat_fullname}
    \bibliography{main}
}

\clearpage
\setcounter{page}{1}
\maketitlesupplementary

\vspace{4pt}
\noindent\textbf{Contents}
\vspace{3pt}
\hrule
\vspace{5pt}
{\small\setlength{\parskip}{2pt}
\noindent\hyperref[app:method]{\textbf{\ref*{app:method}.\enspace Method and Implementation Details}} \dotfill~\pageref{app:method}\par
{\leftskip=1.2em\noindent\hyperref[app:links]{\ref*{app:links}.\enspace Object-Centric Motion Extraction} \dotfill~\pageref{app:links}\par}
{\leftskip=1.2em\noindent\hyperref[app:digital_twin]{\ref*{app:digital_twin}.\enspace Construction and Annotation of the Digital Twin} \dotfill~\pageref{app:digital_twin}\par}
{\leftskip=1.2em\noindent\hyperref[app:loco]{\ref*{app:loco}.\enspace Coarse-Scale Locomotion Synthesis} \dotfill~\pageref{app:loco}\par}
{\leftskip=1.2em\noindent\hyperref[app:kinematic_constraints]{\ref*{app:kinematic_constraints}.\enspace Fine-Scale Manipulation Synthesis} \dotfill~\pageref{app:kinematic_constraints}\par}
{\leftskip=1.2em\noindent\hyperref[app:sonic]{\ref*{app:sonic}.\enspace Fine-tuning SONIC} \dotfill~\pageref{app:sonic}\par}
{\leftskip=1.2em\noindent\hyperref[app:baca]{\ref*{app:baca}.\enspace Implementation Details of BACA} \dotfill~\pageref{app:baca}\par}
\vspace{2pt}
\noindent\hyperref[app:exp_details]{\textbf{\ref*{app:exp_details}.\enspace Experiment Details}} \dotfill~\pageref{app:exp_details}\par
{\leftskip=1.2em\noindent\hyperref[app:ratio_datasets]{\ref*{app:ratio_datasets}.\enspace Datasets in Locomotion-to-Manipulation Ratio Evaluation} \dotfill~\pageref{app:ratio_datasets}\par}
{\leftskip=1.2em\noindent\hyperref[app:sim_eval]{\ref*{app:sim_eval}.\enspace Simulation Evaluation} \dotfill~\pageref{app:sim_eval}\par}
\vspace{2pt}
\noindent\hyperref[app:add_eval]{\textbf{\ref*{app:add_eval}.\enspace Additional Evaluation}} \dotfill~\pageref{app:add_eval}\par
{\leftskip=1.2em\noindent\hyperref[app:baca_psi0]{\ref*{app:baca_psi0}.\enspace More Real-World Evaluation of BACA} \dotfill~\pageref{app:baca_psi0}\par}
{\leftskip=1.2em\noindent\hyperref[app:baca_ablation]{\ref*{app:baca_ablation}.\enspace Ablation Study on BACA Design} \dotfill~\pageref{app:baca_ablation}\par}
{\leftskip=1.2em\noindent\hyperref[app:closed_loop]{\ref*{app:closed_loop}.\enspace Ablation Study on Closed-Loop Synthesis} \dotfill~\pageref{app:closed_loop}\par}
\vspace{2pt}
\noindent\hyperref[app:vis]{\textbf{\ref*{app:vis}.\enspace More Visualizations}} \dotfill~\pageref{app:vis}\par
}
\vspace{3pt}
\hrule
\vspace{8pt}

\section{Method and Implementation Details}
\label{app:method}
In this section, we provide additional formulation and implementation details complementing Sec.~3 of the main paper. Specifically, we detail the object-centric motion extraction process (Sec.~\ref{app:links}), construction and annotation of the digital twin (Sec.~\ref{app:digital_twin}), reference motion generation for locomotion and manipulation (Sec.~\ref{app:loco} and Sec.~\ref{app:kinematic_constraints}), and how these references are executed by our fine-tuned SONIC controller (Sec.~\ref{app:sonic}). Finally, we detail the implementation of BACA (Sec.~\ref{app:baca}).

\subsection{Object-Centric Motion Extraction}
\label{app:links}
Below, we detail how we select task-relevant links, reconstruct scale-aligned object assets, and extract object-centric motions from a single demonstration $\mathcal{D}_0$.
\paragraph{Task-Relevant Link Selection.} Given a single manipulation-only demonstration $\mathcal{D}_0$, we partition it into manipulation segments corresponding to distinct interaction phases. Across all tasks, the task-relevant link set $\mathcal{E}$ is selected from four candidate end-effector links on the humanoid: the left wrist, right wrist, left ankle, and right ankle. For each segment, $\mathcal{E}$ specifies the subset of links actively involved in the interaction.

\paragraph{Asset Reconstruction and Trajectory Extraction.}
At the initial frame of each segment, we segment the target object via SAM~3~\cite{carion2026sam3} and reconstruct its 3D mesh $\mathcal{M}_{\textit{obj}}$ using SAM~3D~\cite{chen2026sam3d}. We align $\mathcal{M}_{\textit{obj}}$ to metric scale using the corresponding depth observation from the head-mounted stereo camera before loading it into the simulator. We then estimate the object's 6D pose with FoundationPose~\cite{wen2024foundationpose}, transform it into the robot base frame $\mathcal{B}$ using calibrated camera extrinsics to obtain $\mathcal{T}_{\mathcal{B}\leftarrow\mathcal{O}}$, and convert the forward-kinematics link trajectories $\mathcal{T}_{\mathcal{B}\leftarrow e}(t)$ ($e \in \mathcal{E}$) into the reusable object-centric representation $\mathcal{T}_{\mathcal{O}\leftarrow e}(t)$ via Eq.~(2) of the main paper.

\subsection{Construction and Annotation of the Digital Twin}
\label{app:digital_twin}
To relocate the extracted object-centric motions across diverse viewpoints and contact configurations, we construct an interactive digital twin that tightly couples photorealistic rendering with physics simulation. Below, we detail the 3DGS appearance reconstruction and workspace annotation, the aligned collision geometry for MuJoCo simulation, and the depth-aware visual compositing pipeline.
\begin{figure}[!t]
    \centering
    \includegraphics[width=1.0\linewidth]{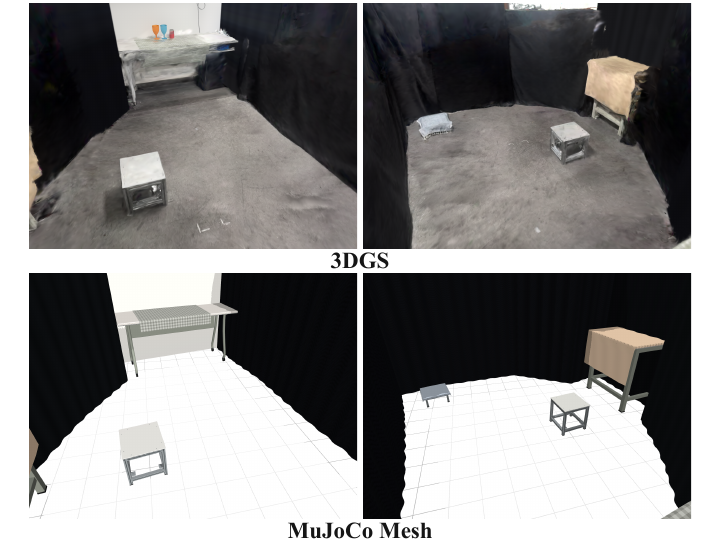}
    \caption{\textbf{Spatially aligned 3DGS appearance and MuJoCo collision geometry of the digital twin.} Top: 3D Gaussian Splatting reconstruction rendered from two viewpoints. Bottom: the corresponding static scene collision mesh $\mathcal{M}_{\textit{scene}}$ in MuJoCo from the same viewpoints.}
    \label{fig:3dgs_mesh}
\end{figure}

\begin{figure}[!t]
    \centering
    \includegraphics[width=1.0\linewidth]{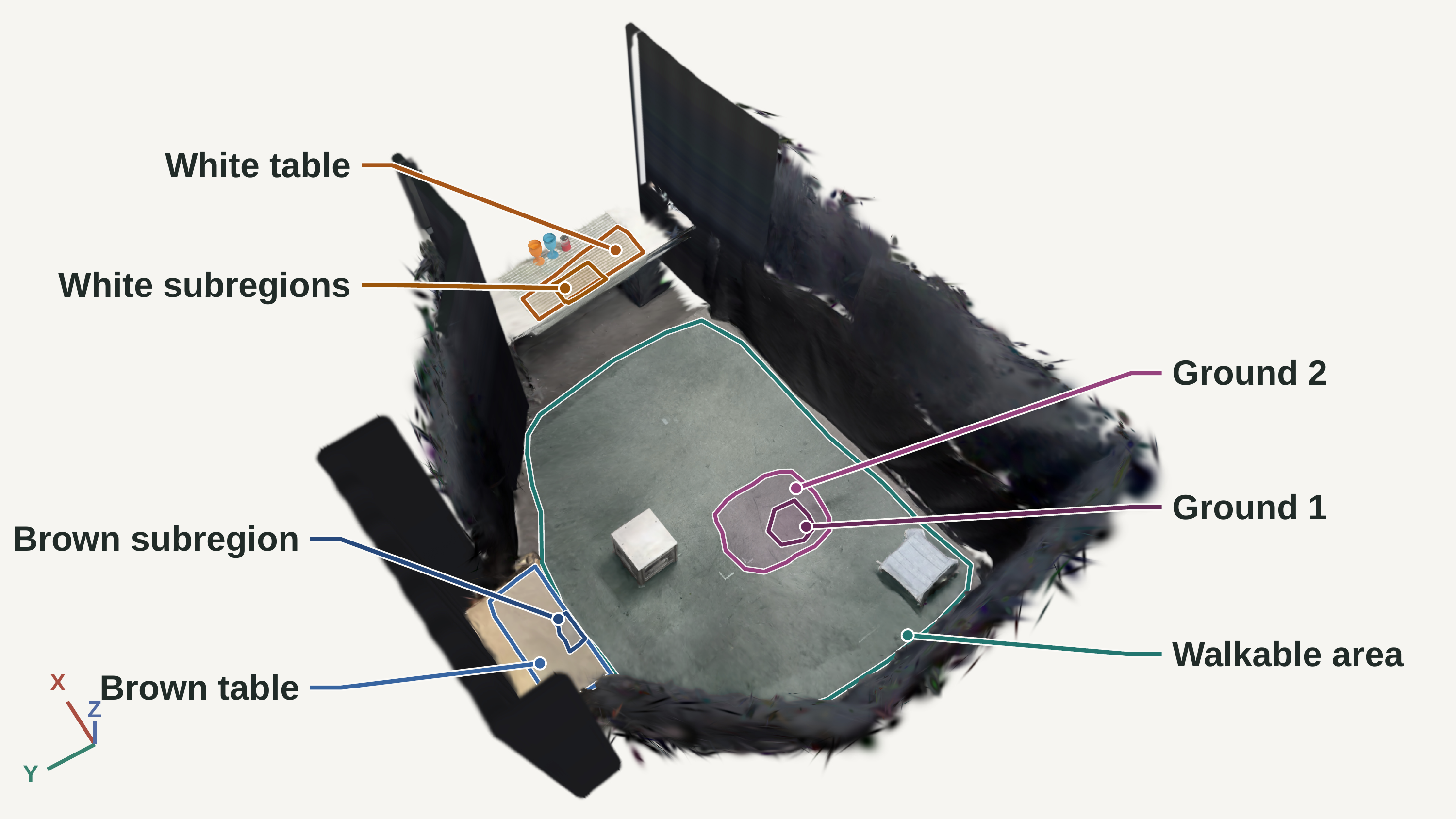}
    \caption{\textbf{Workspace annotations in the digital twin.} Within the aligned world frame, we annotate the walkable area on the floor and feasible object workspaces across the tabletops and floor regions for loco-manipulation synthesis.}
    \label{fig:workspace_annotation}
\end{figure}

\paragraph{3DGS Reconstruction and Annotation.}
Using smartphone scans in the real environment, we reconstruct a photorealistic 3D Gaussian Splatting (3DGS) scene via DN-Splatter~\cite{turkulainen2025dn} with depth and normal supervision, exporting the model at metric scale (shown in the top row of Fig.~\ref{fig:3dgs_mesh}). The construction process takes about 45 minutes. We then calibrate the ground plane, world origin, and coordinate axes to establish a rigid transformation between the 3DGS frame and the simulator world frame, and annotate walkable areas and object workspaces within this coordinate system (shown in Fig.~\ref{fig:workspace_annotation}). Because the extracted object-centric motions are invariant to global coordinates, these annotated workspaces define the feasible domains where the reconstructed objects can be freely relocated and randomly sampled during trajectory synthesis.

\paragraph{Physics Simulation and Scene Geometry.}
We use MuJoCo~\cite{todorov2012mujoco} as our physics simulator, loading the humanoid model, reconstructed object assets $\mathcal{M}_{\textit{obj}}$, and the static scene collision mesh $\mathcal{M}_{\textit{scene}}$ in the aligned world frame (shown in the bottom row of Fig.~\ref{fig:3dgs_mesh}). To construct $\mathcal{M}_{\textit{scene}}$ from the same RGB-D scans, we fuse sensor depth into a TSDF volume via VDBFusion~\cite{vizzo2022vdbfusion}, extract the surface mesh, clean the ground plane, remove isolated fragments, and apply V-HACD convex decomposition for contact and collision resolution. From the same TSDF volume, we also build a Euclidean Signed Distance Field (ESDF), which provides obstacle distances and gradients for reachability checks and collision-free trajectory optimization in cuRoboV2~\cite{sundaralingam2026curobov2}.

\paragraph{State Recording and Visual Compositing.}
During physical rollouts in MuJoCo, we directly record per-frame robot proprioceptive states, actions, and object poses. To synthesize matching visual observations, we render the foreground robot and object meshes alongside the 3DGS background under identical calibrated camera parameters. At each pixel, we compare the foreground mesh depth against the ray-cast depth of the static scene mesh so that tables and walls properly occlude the robot and objects, while taking all visible background colors from the 3DGS rendering.

\subsection{Coarse-Scale Locomotion Synthesis}
\label{app:loco}
Below, we detail how we generate locomotion reference motions $q^{\textit{ref}}$ within the digital twin, covering reachable goal pose sampling, collision-free path planning, and Kimodo conditioning.

\paragraph{Reachable Goal Pose Sampling.}
Given a sampled target object pose within its annotated workspace, we first identify robot base configurations from which the upcoming manipulation segment is kinematically feasible. Specifically, we discretize the surrounding walkable area on a $2\,\text{cm}$ grid and assign each candidate 2D location $(x, y)$ a yaw heading $\psi$ facing the target object. For each candidate $(x, y, \psi)$, we run inverse kinematics (IK) on the active link set $\mathcal{E}$ across three representative keyframes of the manipulation segment: its initial, middle, and final frames. Candidates that admit valid IK solutions across all three frames are retained together with their solved base height $z$, forming a feasible set of reachable goal poses $(x, y, z, \psi)$. For each rollout, we randomly select one pose from this set as the locomotion target $\mathcal{P}_{\textit{goal}}$.

\paragraph{Path Planning and Kimodo Conditioning.}
With $\mathcal{P}_{\textit{goal}}$ selected, we plan a collision-free route and convert it into conditioning constraints for Kimodo~\cite{kimodo} to generate the locomotion reference $q^{\textit{ref}}$. Starting from either a randomized initial state or the terminal state of the preceding manipulation phase, we project ground-level obstacles onto the 2D floor plane, inflate them for safety clearance, and perform $A^*$ search within the walkable area to obtain a collision-free 2D path to $\mathcal{P}_{\textit{goal}}$. We simplify this path into a polyline and retime it at a constant speed of $0.4\,\text{m/s}$ to construct two Kimodo constraints:
\textit{(i) sparse 2D position and heading constraints}, specifying $(x, y, \psi)$ at the start, turning vertices, and endpoint; and
\textit{(ii) boundary full-body poses}, anchoring the start to the current simulated state and the end to a pre-sampled standing pose matching the target height $z$ and $(x, y, \psi)$ of $\mathcal{P}_{\textit{goal}}$, while preserving holding-arm joints when carrying an object.
Conditioned on these constraints, Kimodo outputs the whole-body locomotion reference $q^{\textit{ref}}$, which is subsequently executed by our fine-tuned SONIC controller (Sec.~\ref{app:sonic}) under closed-loop replanning until reaching $\mathcal{P}_{\textit{goal}}$ within tolerance  $\epsilon_{\textit{loco}} = 7\,\text{cm}$.

\subsection{Fine-Scale Manipulation Synthesis}
\label{app:kinematic_constraints}
We generate whole-body manipulation reference motions $q^{\textit{ref}}$ via regularized kinematic optimization once the robot reaches a target workspace. Upon arriving at $\mathcal{P}_{\textit{goal}}$ from the locomotion phase, we map the extracted object-centric motion $\mathcal{T}_{\mathcal{O}\leftarrow e}(t)$ into the robot's current base frame for the sampled target object pose $\mathcal{T}_{\mathcal{B}\leftarrow\mathcal{O}}^{\textit{tar}}$, obtaining desired link trajectories $\mathcal{T}_{\mathcal{B}\leftarrow e}^{\textit{goal}}(t) = \mathcal{T}_{\mathcal{B}\leftarrow\mathcal{O}}^{\textit{tar}}\mathcal{T}_{\mathcal{O}\leftarrow e}(t)$ for $e \in \mathcal{E}$. As described in Sec.~3.2, generating the manipulation reference $q^{\textit{ref}}$ comprises two sequential stages: a collision-free motion-planned approach to the initial frame of the segment, followed by frame-wise inverse kinematics (IK) to track $\mathcal{T}_{\mathcal{B}\leftarrow e}^{\textit{goal}}(t)$. Both stages share the unified optimization formulation:
\begin{equation}
\begin{aligned}
\label{eq:supp_constraint}
    q^* = \arg\min_{q \in \mathcal{Q}} \; & \mathcal{L}_{\textit{std}}(q) + \lambda_{\textit{bal}} \mathcal{L}_{\textit{bal}}(q) \\
    & + \lambda_{\textit{post}} \mathcal{L}_{\textit{post}}(q) + \lambda_{\textit{fov}} \mathcal{L}_{\textit{fov}}(q),
\end{aligned}
\end{equation}
where $\mathcal{L}_{\textit{std}}(q)$ denotes standard trajectory-planning costs during the approach stage and link-pose tracking costs during frame-wise IK. The three regularization terms and their implementation are detailed below.

\paragraph{Whole-Body Balance Constraints.}
To maintain physical balance during manipulation, we constrain the horizontal projection of the upper-body center of mass $c_{xy}(q) \in \mathbb{R}^2$ to stay within a circular region of radius $r$ centered at the midpoint between the two feet, $p_{\textit{mid}}(q) \in \mathbb{R}^2$. Defining the horizontal distance from the center of mass to this midpoint as $d_{\textit{sup}}\big(c_{xy}(q)\big) = \big\|c_{xy}(q) - p_{\textit{mid}}(q)\big\|_2$, we penalize any excursion beyond radius $r$ via:
\begin{equation}
\mathcal{L}_{\textit{bal}}(q) = \max\Big(0,\, d_{\textit{sup}}\big(c_{xy}(q)\big) - r\Big)^2,
\label{eq:app_bal}
\end{equation}
where $r = 10\,\text{cm}$ in our implementation.

\paragraph{Group-wise Posture Constraints.}
To reduce whole-body tracking error during execution, we penalize deviations from the initial posture at the joint-group level. Specifically, $\mathcal{G}_{\textit{joint}}$ consists of five joint groups covering all 29~DoFs: two 7-DoF arm groups and two 6-DoF leg groups associated with the four candidate task-relevant links, along with a 3-DoF waist group. The group-wise posture cost is defined as:
\begin{equation}
\mathcal{L}_{\textit{post}}(q) = \sum_{g \in \mathcal{G}_{\textit{joint}}} w_g(\mathcal{E}) \, \big\| q_g - q_{g,0} \big\|_2^2,
\label{eq:app_post}
\end{equation}
where $q_g$ is the joint configuration of group $g$, $q_{g,0}$ is its starting configuration before the current planning or IK stage, and $w_g(\mathcal{E}) > 0$ is its task-dependent weight. For each manipulation segment, an arm or leg group is active if its corresponding wrist or ankle link belongs to $\mathcal{E}$, and inactive otherwise. We assign $w_g(\mathcal{E})$ according to this distinction as listed in Table~\ref{tab:posture_weights}, lightly regularizing active groups while imposing stronger penalties on inactive groups.

\begin{table}[!t]
    \centering
    \caption{Group-wise posture weights $w_g(\mathcal{E})$ for upper-body and lower-body tasks.}
    \label{tab:posture_weights}
    \small
    \setlength{\tabcolsep}{4pt}
    \begin{tabular*}{\linewidth}{@{\extracolsep{\fill}}lccc@{}}
        \toprule
        Joint Group & DoF & Upper-Body & Lower-Body \\
        \midrule
        Arm (active)   & 7 & 0.1    & --     \\
        Arm (inactive) & 7 & 0.5    & 10,000 \\
        \addlinespace[2pt]
        Waist          & 3 & 10     & 10     \\
        \addlinespace[2pt]
        Leg (active)   & 6 & --     & 0.1    \\
        Leg (inactive) & 6 & 10,000 & 4      \\
        \bottomrule
    \end{tabular*}
\end{table}

\paragraph{Field-of-View Constraints.}
To ensure egocentric visual observability during synthesis, we construct a 3D keypoint set $\mathcal{P}$ consisting of the task-relevant links $e \in \mathcal{E}$ and the 3D bounding-box vertices of the target object. Using forward kinematics and the calibrated camera parameters, each point $x \in \mathcal{P}$ is projected onto the egocentric image plane to obtain its 2D pixel coordinate $u_x(q)$. Let $d_{\textit{border}}(u_x(q))$ denote the signed distance from $u_x(q)$ to the nearest image boundary, which is positive inside the frame and negative outside. We penalize any keypoint with $d_{\textit{border}}(u_x(q)) < m$ via:
\begin{equation}
\mathcal{L}_{\textit{fov}}(q) = \sum_{x \in \mathcal{P}} \max\Big(0,\, m - d_{\textit{border}}\big(u_x(q)\big)\Big)^2,
\label{eq:app_fov}
\end{equation}
where $m = 80$~pixels in our implementation.

\paragraph{Optimization Implementation and Execution.}
We build our kinematic optimizer on top of cuRoboV2~\cite{sundaralingam2026curobov2}, integrating $\mathcal{L}_{\textit{bal}}$, $\mathcal{L}_{\textit{post}}$, and $\mathcal{L}_{\textit{fov}}$ directly into its objective for both the motion-planned approach and frame-wise IK stages. In Eq.~\ref{eq:supp_constraint}, we set $\lambda_{\textit{bal}} = 1$, $\lambda_{\textit{post}} = 5$, and $\lambda_{\textit{fov}} = 500$. We further optimize the solver, enabling it to solve the motion-planned approach and frame-wise IK stages in 2.6~s and 0.9~s on average, respectively. The resulting whole-body reference $q^{\textit{ref}}$ is executed by our fine-tuned SONIC controller (Sec.~\ref{app:sonic}) under closed-loop replanning, synchronized with the recorded hand open/close commands. Finally, to enrich local interaction diversity without redundant locomotion rollouts, we resample target object poses $M = 4$ times within the local workspace from the reached base state and repeat this manipulation synthesis procedure.

\begin{figure*}[!t]
    \centering
    \includegraphics[width=1\linewidth]{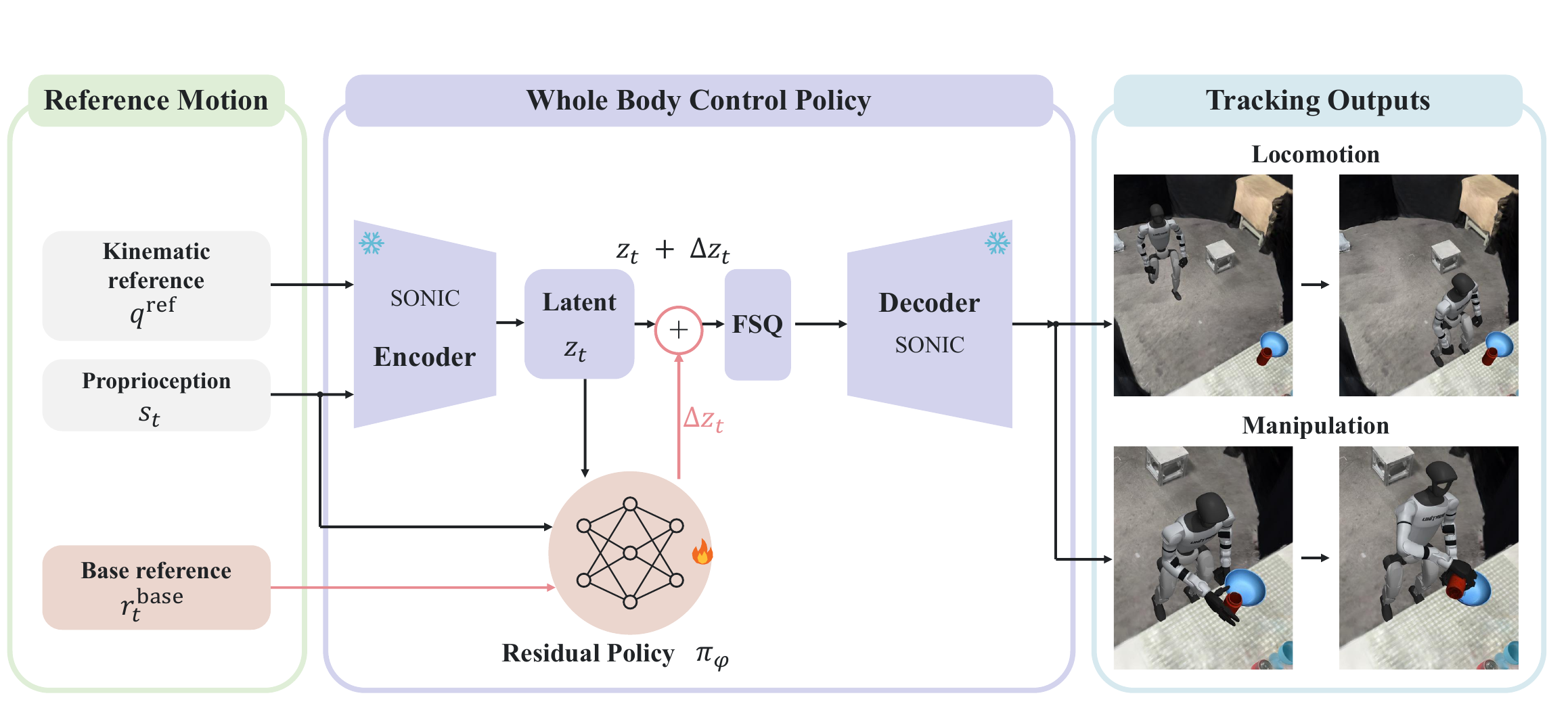}
    \caption{\textbf{Overview of SONIC fine-tuning.} The pretrained SONIC encoder, FSQ, and decoder remain frozen while a lightweight adaptor policy $\pi_\varphi$ is trained in the latent space. Given the kinematic reference $q^{\text{ref}}$ and proprioception $s_t$, the frozen encoder produces the latent $z_t$. Conditioned on $z_t$, $s_t$, and the base reference $r_t^{\text{base}}$, $\pi_\varphi$ predicts a latent residual $\Delta z_t$ to modulate $z_t$ before passing through FSQ and the frozen decoder, enabling accurate whole-body tracking across both locomotion and manipulation.}
    \label{fig:sonic_residual}
\end{figure*}

\begin{table}[!t]
    \centering
    \caption{PPO hyperparameters for fine-tuning the residual SONIC policy.}
    \label{tab:sonic_hparams}
    \small
    \setlength{\tabcolsep}{4pt}
    \begin{tabular*}{\linewidth}{@{\extracolsep{\fill}}lr@{}}
        \toprule
        Hyperparameter & Value \\
        \midrule
        Number of environments & 5,120 \\
        Steps per environment & 24 \\
        Learning epochs & 5 \\
        Number of mini-batches & 4 \\
        Iterations & 50,000 \\
        \addlinespace[2pt]
        Discount factor ($\gamma$) & 0.99 \\
        GAE parameter ($\lambda$) & 0.95 \\
        Clip ratio ($\epsilon$) & 0.2 \\
        Initial learning rate & $2 \times 10^{-5}$ \\
        Adaptive learning rate range & $[1 \times 10^{-5},\, 2 \times 10^{-4}]$ \\
        Target KL divergence & 0.01 \\
        Entropy coefficient & 0.01 \\
        Max gradient norm & 0.1 \\
        Initial exploration std & 0.05 \\
        \bottomrule
    \end{tabular*}
\end{table}

\subsection{Fine-tuning SONIC}
\label{app:sonic}
Below, we detail how we fine-tune SONIC~\cite{sonic} in its latent space to accurately execute the locomotion and manipulation reference motions $q^{\textit{ref}}$ from Sec.~\ref{app:loco} and Sec.~\ref{app:kinematic_constraints}.

\paragraph{Residual Policy.}
To improve the global root-tracking accuracy of pretrained SONIC, we freeze its original encoder, finite scalar quantizer (FSQ), and decoder, and train a lightweight residual adaptor policy $\pi_\varphi$ in the 64-D latent space. As shown in Fig.~\ref{fig:sonic_residual}, given a 247-D input concatenating the original encoder latent $z_t$, a 10-frame root reference trajectory $r_t^{\textit{base}}$ expressed in the current pelvis frame, and the current proprioceptive state $s_t$, $\pi_\varphi$ predicts the 64-D residual mean $\mu_{\textit{res}} \in \mathbb{R}^{64}$ and standard deviation $\sigma_{\textit{res}} \in \mathbb{R}^{64}$. The policy samples latent corrections $\Delta z_t$ using $\mu_{\textit{res}}$ and $\sigma_{\textit{res}}$ during training and uses $\mu_{\textit{res}}$ directly at inference. The modulated latent $\tilde{z}_t = z_t + 0.1\,\Delta z_t$ is then passed through the frozen FSQ and decoder to generate 29-DoF whole-body actions. We implement $\pi_\varphi$ as a three-hidden-layer MLP with hidden dimensions $(512, 256, 128)$ and SiLU activations.

\paragraph{Reward and PPO Training.}
We train $\pi_\varphi$ with PPO on SONIC's training dataset, augmenting the original tracking rewards with a fine-grained pelvis position reward:
\begin{equation}
r_{\textit{fine}}(t) = 0.5 \exp\!\left(-\frac{\big\|p_t^{\textit{ref}} - p_t\big\|_2^2}{0.1^2}\right),
\label{eq:sonic_reward}
\end{equation}
where $p_t^{\textit{ref}}, p_t \in \mathbb{R}^3$ denote the reference and measured pelvis positions in the world frame. The PPO objective combines policy, value, and entropy terms with an $L_2$ penalty on the residual mean $\mu_{\textit{res}}$:
\begin{equation}
\mathcal{L} = \mathcal{L}_{\textit{PPO}} + \mathcal{L}_{\textit{value}} - 0.01\,\mathcal{H}(\pi_\varphi) + \frac{0.1}{64}\,\|\mu_{\textit{res}}\|_2^2.
\label{eq:sonic_loss}
\end{equation}
All training hyperparameters are summarized in Table~\ref{tab:sonic_hparams}.

\begin{figure*}
    \centering
    \includegraphics[width=1\linewidth]{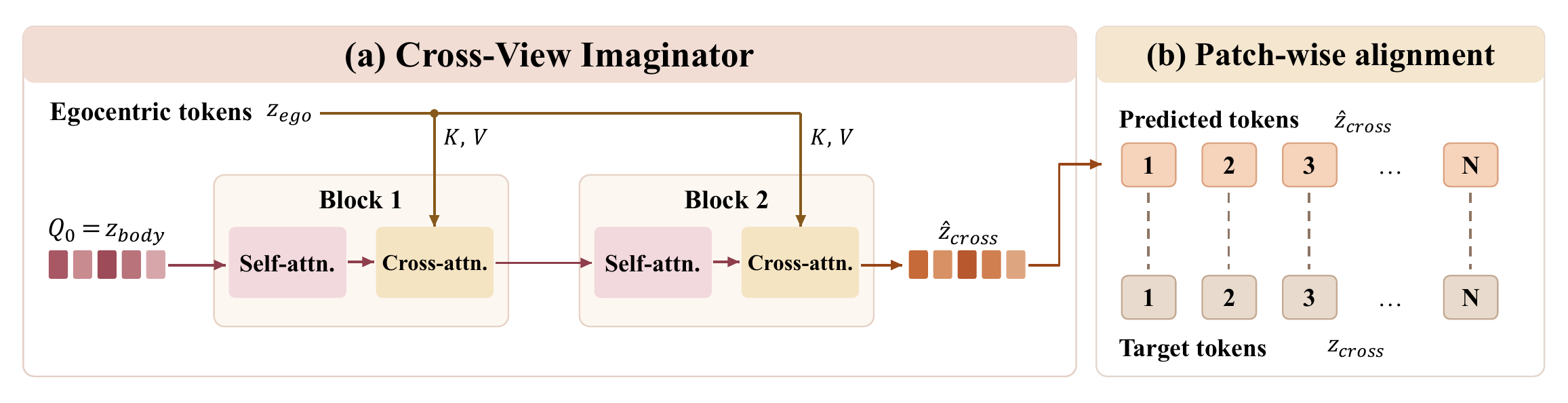}
    \caption{\textbf{Overview of the BACA architecture.} \textbf{(a) Cross-View Imaginator:} Whole-body pose tokens $\mathbf{z}_{body}$ ($Q_0$) attend to egocentric tokens $\mathbf{z}_{ego}$ ($K, V$) through two alternating self-attention and cross-attention blocks to synthesize exocentric tokens $\hat{\mathbf{z}}_{cross}$. \textbf{(b) Patch-wise alignment:} Each predicted token in $\hat{\mathbf{z}}_{cross}$ is aligned patch-by-patch with the corresponding exocentric target token in $\mathbf{z}_{cross}$.}
    \label{fig:baca_detail}
\end{figure*}

\subsection{Implementation Details of BACA}
\label{app:baca}
Below, we provide the architectural details of Body-Anchored Cross-View Alignment.

Before encoding, the egocentric observation $\mathcal{O}_{\textit{ego}}$, the rendered whole-body pose image $\mathcal{O}_{\textit{body}}$, and the visibility-aware exocentric target $\tilde{\mathcal{O}}_{\textit{cross}}$ are cropped and resized to the same spatial resolution. Passing each image through the shared frozen vision encoder $\mathbf{E}$ of the VLM backbone produces an identical sequence of $N$ visual tokens of dimension $d$, yielding $\mathbf{z}_{\textit{ego}}, \mathbf{z}_{\textit{body}}, \mathbf{z}_{\textit{cross}} \in \mathbb{R}^{N \times d}$. Within the Cross-View Imaginator, $\mathbf{z}_{\textit{body}}$ serves as the query tokens and $\mathbf{z}_{\textit{ego}}$ serves as the keys and values across $L = 2$ alternating self-attention and cross-attention layers, preserving the $N \times d$ token shape throughout. Each self-attention layer uses bidirectional attention over all $N$ body tokens. The resulting tokens $\hat{\mathbf{z}}_{\textit{cross}} \in \mathbb{R}^{N \times d}$ are aligned patch-wise with the corresponding tokens of $\mathbf{z}_{\textit{cross}}$ via Eq.~(4) of the main paper, and then concatenated with $\mathbf{z}_{\textit{ego}}$ and language tokens for the VLM backbone (Fig.~\ref{fig:baca_detail}).

\section{Experiment Details}
\label{app:exp_details}

\subsection{Datasets in Locomotion-to-Manipulation Ratio Evaluation}
\label{app:ratio_datasets}

We construct four Sim-800 variants on the \textit{Water pouring} task with unique locomotion-to-manipulation ratios of $4{:}1$, $1{:}1$, $1{:}4$, and $1{:}8$. The $1{:}1$ baseline pairs $800$ unique locomotion phases one-to-one with $800$ unique manipulation phases. For $1{:}4$ and $1{:}8$, we reuse $200$ and $100$ unique locomotion rollouts across $4$ and $8$ resampled manipulation phases each, respectively, still totaling $800$ complete trajectories. Because distinct locomotion rollouts terminate at different robot states and cannot share an identical manipulation phase, we build $4{:}1$ by removing the manipulation phase from $600$ of the $800$ unique trajectories, leaving $800$ unique locomotion and $200$ unique manipulation phases. We then adjust training sampling weights on $4{:}1$ to match the locomotion-to-manipulation sampling frequencies of the other variants.

\subsection{Simulation Evaluation}
\label{app:sim_eval}

\begin{figure*}[!t]
    \centering
    \includegraphics[width=1.0\linewidth]{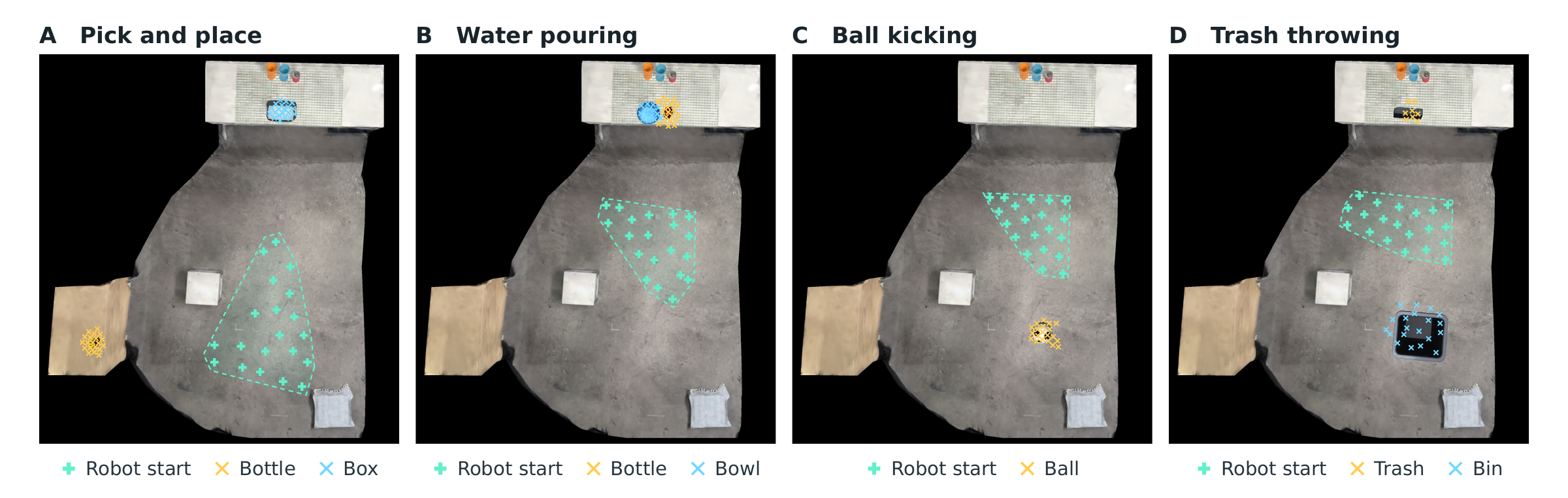}
    \caption{\textbf{Spatial sampling distributions for simulation evaluation across the four tasks.} Top-down views of the digital twin illustrate the evaluation layouts for (A)~\textit{Pick and place}, (B)~\textit{Water pouring}, (C)~\textit{Ball kicking}, and (D)~\textit{Trash throwing}. Green $+$ markers within each dashed region indicate the $20$ sampled robot starting positions, while yellow and blue $\times$ markers denote the $20$ sampled object placement configurations.}
    \label{fig:data_range}
\end{figure*}

As shown in Fig.~\ref{fig:data_range}, for each task, we sample $20$ robot starting poses and $20$ object placement configurations from the same robot initialization and object workspace ranges used during dataset construction, forming $400$ test cases per task. In each trial, the robot is initialized at the sampled starting pose and allowed to stabilize in a standing posture before policy inference begins. Throughout the rollout, all physics computation runs in the digital twin's simulator, and the visual observation at each inference step is rendered using the same depth-aware compositing pipeline as during data recording.

\section{Additional Evaluation}
\label{app:add_eval}

\begin{table}[!t]
    \centering
    \caption{Real-world model performance of BACA with $\Psi_0$.}
    \label{tab:baca_psi0}
    \small
    \setlength{\tabcolsep}{4pt}
    \begin{tabular*}{\linewidth}{@{\extracolsep{\fill}}lcccc@{}}
        \toprule
        Model & \shortstack{Pick and\\place} & \shortstack{Water\\pouring} & \shortstack{Trash\\throwing} & \shortstack{Ball\\kicking} \\
        \midrule
        $\Psi_0$                 & 5/10 & 7/10 & 6/10 & 7/10 \\
        $\Psi_0$ + \textbf{BACA} & \textbf{7/10} & \textbf{8/10} & \textbf{7/10} & \textbf{9/10} \\
        \bottomrule
    \end{tabular*}
\end{table}

\subsection{More Real-World Evaluation of BACA}
\label{app:baca_psi0}

We further evaluate the real-world performance of $\Psi_0$~\cite{wei2026psi0} integrated with BACA across the same four tasks over 10 trials each. Both $\Psi_0$ and $\Psi_0$ + BACA are trained on the same Sim-800 dataset and deployed on the real robot using only onboard egocentric observations and proprioception. As shown in Table~\ref{tab:baca_psi0}, equipping $\Psi_0$ with BACA improves real-world success rates across tasks, confirming that body-anchored exocentric imagination transfers effectively across VLA architectures.

\subsection{Ablation Study on BACA Design}
\label{app:baca_ablation}

To validate our body-anchored query design and visibility-aware exocentric supervision, we conduct a $2 \times 2$ ablation study in the digital twin by training only the Cross-View Imaginator while keeping the vision encoder $\mathbf{E}$~\cite{bai2025qwen3vl} frozen. Specifically, we ablate two design choices: (1) using the rendered whole-body pose features $\mathbf{z}_{\textit{body}} = \mathbf{E}(\mathcal{O}_{\textit{body}})$ as queries versus standard learnable queries, and (2) supervising with the visibility-aware masked target $\tilde{\mathcal{O}}_{\textit{cross}}$ versus the raw unmasked exocentric view $\mathcal{O}_{\textit{cross}}$. For each configuration, we measure latent reconstruction accuracy between the predicted exocentric representation $\hat{\mathbf{z}}_{\textit{cross}}$ and its corresponding target feature using cosine similarity and mean squared error (MSE).

\begin{table}
    \centering
    \caption{Ablation on query input and exocentric supervision for the Cross-View Imaginator, with the vision encoder $\mathbf{E}$ frozen.}
    \label{tab:baca_ablation}
    \small
    \setlength{\tabcolsep}{6pt}
    \begin{tabularx}{\linewidth}{Xcc}
        \toprule
        Configuration & Cos. Sim. $\uparrow$ & MSE $\downarrow$ \\
        \midrule
        Learnable + Unmasked                 & 0.8645 & 0.1261 \\
        Learnable + Masked                   & 0.8944 & 0.0971 \\
        Body anchor + Unmasked               & 0.8644 & 0.1326 \\
        \rowcolor{gray!15}
        Body anchor + Masked (\textbf{Ours}) & \textbf{0.9095} & \textbf{0.0857} \\
        \bottomrule
    \end{tabularx}
\end{table}

As shown in Table~\ref{tab:baca_ablation}, using the rendered whole-body pose $\mathcal{O}_{\textit{body}}$ as queries improves both cosine similarity and MSE over learnable queries. This confirms that the body anchor effectively bridges the cross-view gap between the egocentric and exocentric views. In contrast, the unmasked target $\mathcal{O}_{\textit{cross}}$ cannot be reliably learned under either query type, as background regions outside the egocentric field of view are uninferable from $\mathcal{O}_{\textit{ego}}$. This validates our visibility-aware supervision, and combining the body anchor with $\tilde{\mathcal{O}}_{\textit{cross}}$ achieves the best latent reconstruction performance.

\newpage
\begin{table}[!t]
    \centering
    \caption{Ablation on closed-loop replanning for trajectory synthesis success rate (\%).}
    \label{tab:closed_loop}
    \small
    \setlength{\tabcolsep}{6pt}
    \begin{tabularx}{\linewidth}{Xc}
        \toprule
        Synthesis Strategy & Success Rate (\%) $\uparrow$ \\
        \midrule
        Open-loop (w/o replanning)  & 70.18\phantom{\,($\uparrow$\,5.21)} \\
        \rowcolor{gray!15}
        Closed-loop (\textbf{Ours}) & \textbf{75.39}\,(\textcolor{green!50!black}{$\uparrow$\,5.21}) \\
        \bottomrule
    \end{tabularx}
\end{table}

\subsection{Ablation Study on Closed-Loop Synthesis}
\label{app:closed_loop}

To evaluate the impact of closed-loop replanning during coarse-fine data synthesis, we compare trajectory synthesis success rates with and without closed-loop execution in the digital twin. In the open-loop baseline, the fine-tuned SONIC controller executes the planned locomotion and manipulation references once without monitoring tracking errors or replanning. In contrast, our closed-loop pipeline checks goal-pose and link-tracking errors against the tolerance thresholds and triggers regeneration or replanning when needed. As shown in Table~\ref{tab:closed_loop}, closed-loop replanning improves the overall synthesis success rate from $70.18\%$ to $75.39\%$, confirming its effectiveness in improving execution reliability during data generation.

\section{More Visualizations}
\label{app:vis}

\begin{figure}[!t]
    \centering
    \includegraphics[width=1.0\linewidth]{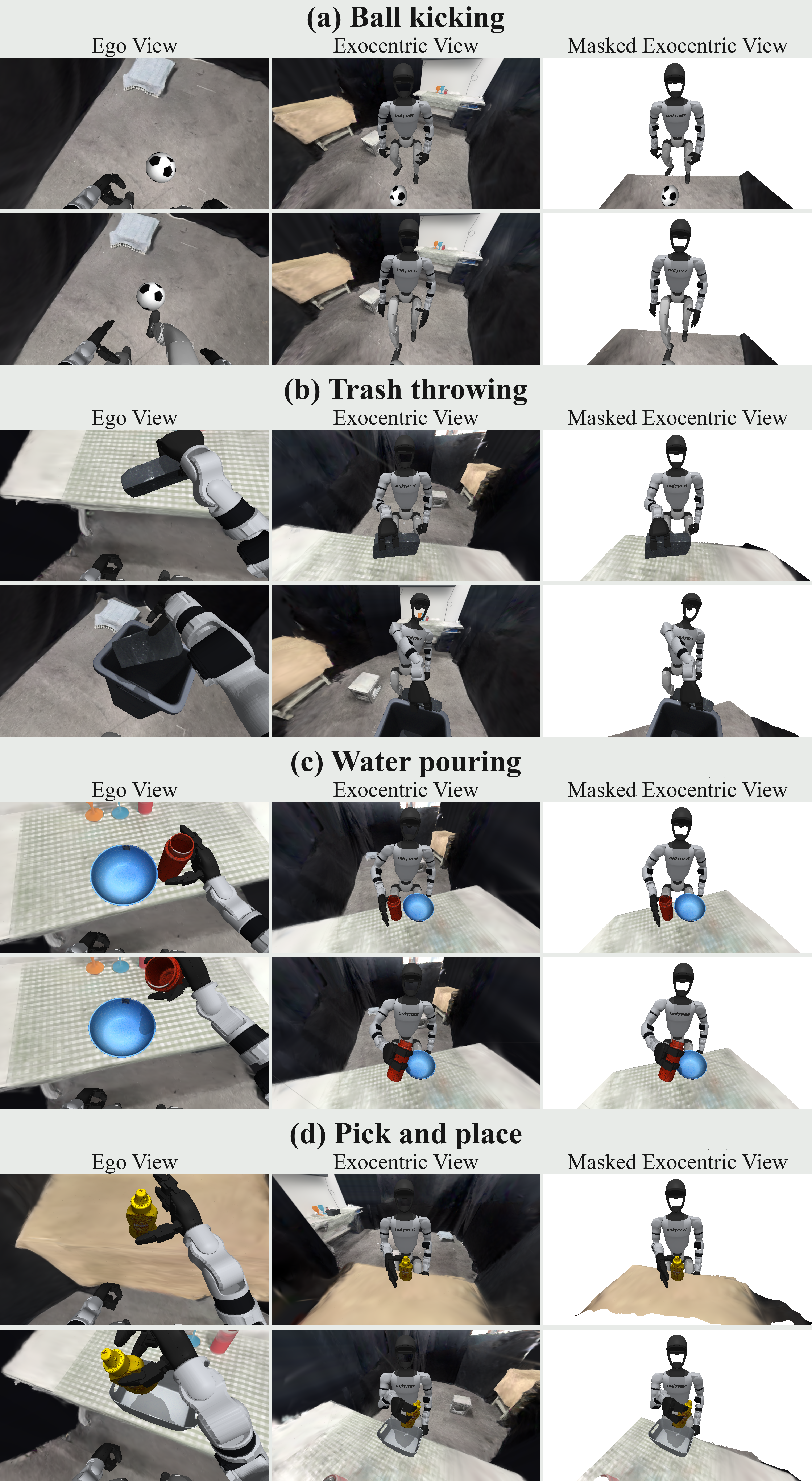}
    \caption{\textbf{Visualization of synthesized multi-view observations in the digital twin.} We show two sequential frames for each of the four tasks: (a)~\textit{Ball kicking}, (b)~\textit{Trash throwing}, (c)~\textit{Water pouring}, and (d)~\textit{Pick and place}. Each frame displays three aligned views from left to right: the onboard egocentric observation $\mathcal{O}_{\textit{ego}}$, the raw exocentric rendering $\mathcal{O}_{\textit{cross}}$ from the virtual camera, and the visibility-aware masked exocentric target $\tilde{\mathcal{O}}_{\textit{cross}}$ used for BACA supervision.}
    \label{fig:syn_vis}
\end{figure}

\begin{figure}[!t]
    \centering
    \includegraphics[width=1.0\linewidth]{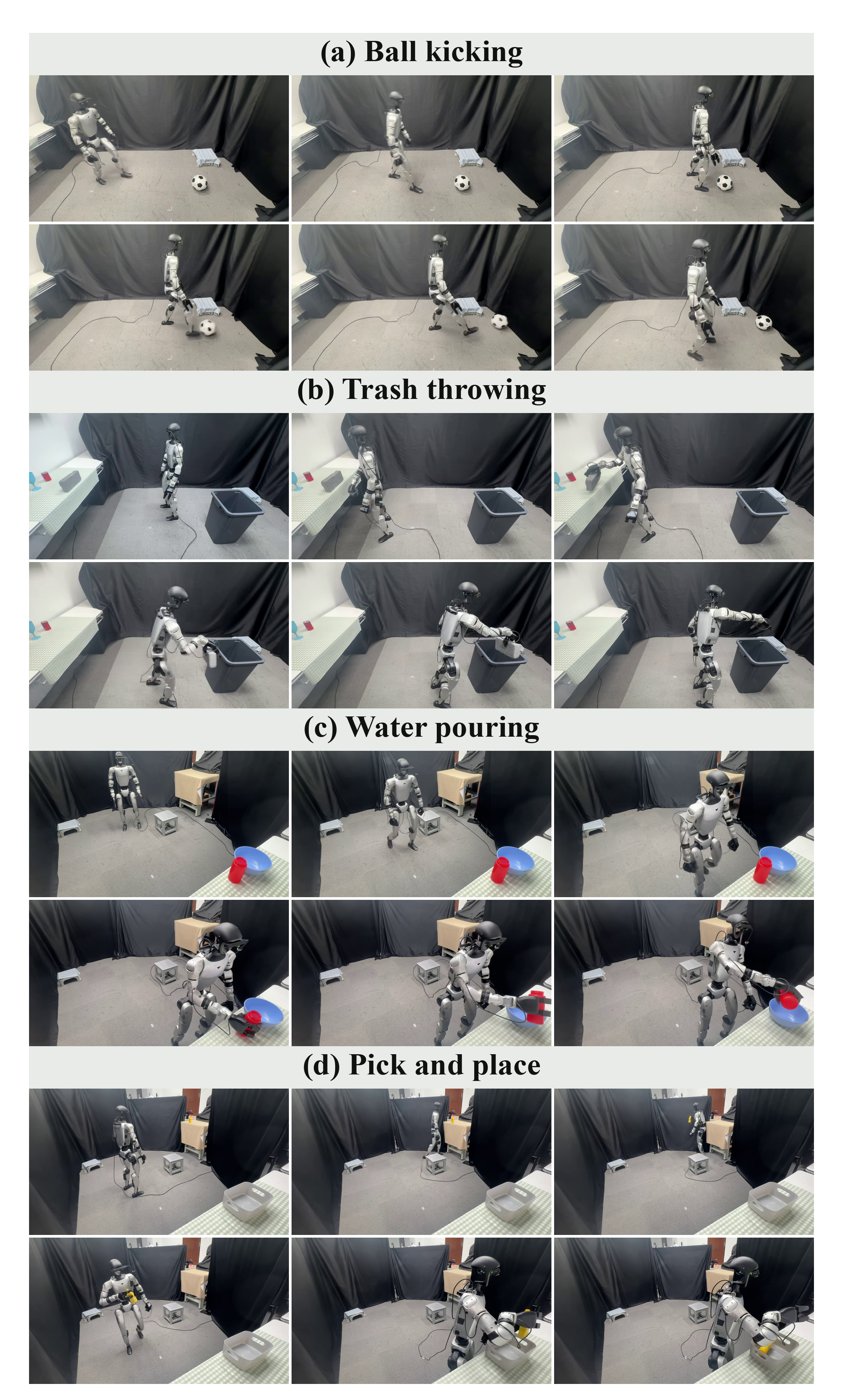}
    \caption{\textbf{Qualitative real-world rollouts on the physical Unitree G1.} We show six sequential frames (left to right, top to bottom) for each of the four tasks: (a)~\textit{Ball kicking}, (b)~\textit{Trash throwing}, (c)~\textit{Water pouring}, and (d)~\textit{Pick and place}. Trained exclusively on synthetic trajectories with BACA, the policy transfers zero-shot to the real robot using only onboard egocentric observations and proprioception.}
    \label{fig:real_world}
\end{figure}

Fig.~\ref{fig:syn_vis} provides additional visualizations of our synthetic data. Fig.~\ref{fig:real_world} shows our real world deployment with BACA.

\clearpage

\end{document}